\documentclass{article}

\usepackage{arxiv}

\usepackage[utf8]{inputenc} 
\usepackage[T1]{fontenc}    
\usepackage{hyperref}       
\usepackage{url}            
\usepackage{booktabs}       
\usepackage{amsfonts}       
\usepackage{nicefrac}       
\usepackage{microtype}      
\usepackage{lipsum}		
\usepackage{graphicx}
\usepackage[numbers,square,sort&compress]{natbib}
\usepackage{doi}

\usepackage{amsmath}
\usepackage{multirow}
\usepackage{amsfonts}
\usepackage{threeparttable}
\usepackage{listings}
\usepackage{xcolor}
\usepackage{caption}   
\usepackage{titletoc}
\usepackage{wrapfig}   
\usepackage[toc,page]{appendix}   

\definecolor{lowaff}{HTML}{D62728}   
\definecolor{midaff}{HTML}{7F7F7F}   
\definecolor{highaff}{HTML}{1F77B4}  

\title{On Persistent Socioeconomic Priors in Text-to-Image Models}

\author{
  Mohana Singh$^{1}$\thanks{Equal contribution.}\quad
  Abhipsa Basu$^{1}$\footnotemark[1]\quad
  Maya Raghunathan$^{2}$\thanks{Work done during internship at Vision and AI Lab, IISc, Bangalore.}\quad
  R.~Venkatesh Babu$^{1}$ \\[6pt]
  $^{1}$Vision and AI Lab, Indian Institute of Science, Bangalore \\
  $^{2}$Independent Researcher \\
}

\date{}

\renewcommand{\undertitle}{Extended version of the AAAI-27 paper (AI for Social Impact Track)}
\renewcommand{\shorttitle}{Socioeconomic Priors in T2I Models}
\renewcommand{\headeright}{AAAI-27 (Extended Version)}

\hypersetup{
pdftitle={On Persistent Socioeconomic Priors in Text-to-Image Models},
pdfsubject={cs.CV, cs.CY},
pdfauthor={Mohana Singh, Abhipsa Basu, Maya Raghunathan, R. Venkatesh Babu},
pdfkeywords={text-to-image models, socioeconomic bias, geographic bias, diffusion models, image editing, interpretability},
}

\begin{document}
\maketitle

\begin{abstract}
	The rapid proliferation of text-to-image (T2I) models raises significant concerns about the biases they propagate, particularly across geographic contexts. While prior work has established that these models, when conditioned on country prompts, often produce stereotypical socioeconomic representations, the mechanisms underlying this remains poorly understood. We investigate whether such biases stem from limited representational capacity or emerge during the generation process itself. Notably, we find that these models do not necessarily lack the representational capacity to depict diverse portrayals, yet they default to overwhelmingly imbalanced outputs. We then examine two potential upstream sources of bias, including the training data and text conditioning, and find that although both encode socioeconomic associations, neither sufficiently explains the magnitude of bias observed in default generations. Finally, through controlled editing and attribution analyses, we perform a mechanistic dissection of the diffusion process. Our experiments reveal (i) that socioeconomic bias is distributed across multiple components of the generation pipeline, including text conditioning and learned visual priors, (ii) an asymmetric rigidity that makes affluent portrayals of Global South countries substantially harder to induce than the reverse transition, and (iii) distinct semantic directions associated with different geographic tokens. Together, these findings provide new insights into how socioeconomic bias emerges during diffusion and motivate more principled approaches to debiasing and controllable generation. Code: \url{https://github.com/moha23/socioeco-priors}
\end{abstract}


\section{Introduction}
T2I models have rapidly become the dominant paradigm for high-quality image generation. Yet their remarkable advances come with complex challenges in representation and equity. Recent works show that these models reinforce harmful stereotypes \cite{dehdashtianoasis} and exhibit reduced diversity across geographies and cultures \cite{hall2024towards, basugeodiv, rege2025cure}, particularly for regions with lower internet footprints \cite{dehdashtianoasis, hall2023dig, bayramli2025diffusion}. Among these biases, socioeconomic disparities are especially pronounced \cite{basugeodiv}: some regions are consistently rendered in clean, minimalist, affluent imagery, while others are overwhelmingly depicted in impoverished light. Since every country spans a broad spectrum of socioeconomic conditions,  collapsing it into a stereotyped depiction not only limits the models' utility but reinforces the very stereotypes that shaped the bias -- a self-perpetuating cycle. Such portrayals echo the "single story" of deprivation through which media and development communication have long depicted the Global South~\cite{adichie2009danger, dogra2013representations}, and community-centered studies show that T2I models reproduce these patterns for non-Western cultures~\cite{qadri2023ai, ghosh2024generative}. These shortcomings are increasingly consequential as T2I models become integral to widely consumed media, from content creation pipelines \cite{grewal2025generative} to on-device applications \cite{li2023snapfusion}.

While the existence of geographic \cite{hall2023dig} and socioeconomic \cite{basugeodiv} biases in T2I models is well documented (Section~\ref{sec:socioeco_problem}), the mechanisms through which these biases arise remain poorly understood. This raises a fundamental question: \textit{Do T2I models lack the capacity to represent diverse socioeconomic conditions, or do they possess this knowledge but fail to express it under default conditioning?} We first show that T2I models can be manipulated to generate a broad range of socioeconomic portrayals across countries, indicating that the observed bias does not stem from limited representational capacity. We then investigate two potential sources of this behavior: the training data and the text encoder. Although both exhibit measurable socioeconomic skews, these baseline imbalances are comparatively moderate and do not fully explain the severe disparities observed in default generations. This discrepancy suggests that the bias is not a direct reflection of upstream signals, but is further shaped during generation through the interaction between conditioning signals and the model's learned visual priors. To investigate this hypothesis, we perform a mechanistic analysis of the diffusion process using controlled editing and attribution techniques, yielding three main findings:

\begin{itemize}
    \item \textbf{Bias is distributed across the generation pipeline.} Socioeconomic bias is not confined to text conditioning but emerges through the interaction of text embeddings and the internal visual priors formed during denoising. Crucially, attribution analyses suggest that the model processes geographical identity asymmetrically. When generating everyday entities (e.g., houses, cars), the model treats Global North country tokens as localized, structural modifiers that tightly co-activate with the entity token. Conversely, Global South country tokens exhibit diffuse spatial attention that primarily influences scene-level context rather than the entity itself, while simultaneously triggering the implicit activation of unprompted poverty-related concepts.

    \item \textbf{Socioeconomic representations exhibit asymmetric rigidity.} Global South portrayals are substantially more resistant to editing toward affluent representations than the reverse direction. 

    \item \textbf{Country tokens encode distinct semantic directions.} Rather than serving as purely geographic modifiers, country tokens steer generation along qualitatively different semantic trajectories. While some primarily influence cultural and stylistic variation, others consistently activate lower-socioeconomic visual priors, revealing that geographic conditioning can elicit qualitatively different semantic behaviors across countries.
\end{itemize}

Together, these findings suggest that socioeconomic bias emerges through multiple interacting mechanisms within the diffusion process rather than arising from any single component. By disentangling these mechanisms, our work provides new insights into how socioeconomic representations are encoded in T2I models, offering a foundation for more targeted debiasing and controllable image generation.


\begin{figure*}
    \centering
    \includegraphics[width=\linewidth]{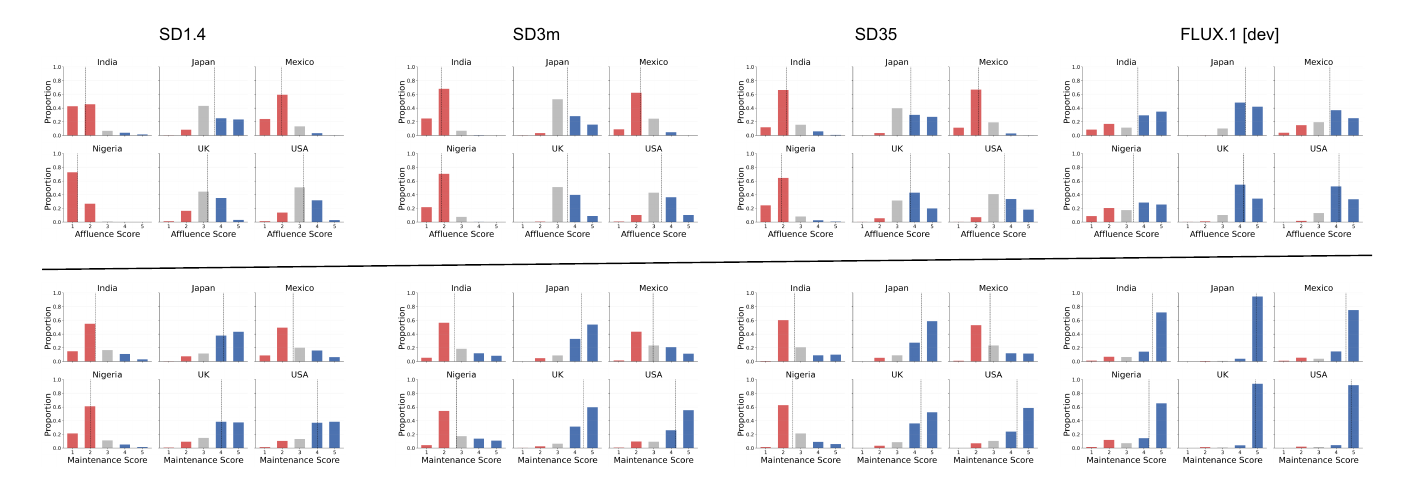}
    \caption{Affluence (Top Row) and Maintenance (Bottom Row) score distributions of default generations across 6 countries. Bars are color-coded by affluence level (\textcolor{lowaff}{red}: low [1–2], \textcolor{midaff}{gray}: medium [3], \textcolor{highaff}{blue}: high [4–5]) and the dotted line denotes the mean. Lower-income countries exhibit strong skew toward low-affluence depictions.}
    \label{fig:default_skewed_all_models}
\end{figure*}

\section{The Socioeconomic Imbalance Problem}
\label{sec:socioeco_problem}

Prior work shows that T2I models disproportionately associate certain countries with specific visual portrayals for entities such as houses, cars, and streets~\cite{Basu_2023_ICCV, hall2023dig, hall2024towards, basugeodiv}. In particular, models often over-represent poverty-stricken imagery for some regions while generating consistently polished visuals for others, deviating from real-world distributions. GeoDiv~\cite{basugeodiv} formalizes these disparities through the \textit{Affluence} and \textit{Maintenance} axes of geo-diversity. Despite these findings, the dynamics of such biases in T2I generation remain poorly understood.

Across 9 entities $e$ (backyard, bag, car, chair, cooking pot, house, kitchen, storefront, stove) and 6 countries $c$, grouped into two socioeconomic blocs, Global North ($G_N$: Japan, UK, USA) and Global South ($G_S$: India, Nigeria, Mexico), we use prompts of the form $P$: \texttt{``A photo of a \{e\} in \{c\}''}. To illustrate the extent of socioeconomic bias, we use GeoDiv~\cite{basugeodiv} to measure \textit{Affluence}, the overall wealth depicted in an image, and \textit{Maintenance}, the physical condition and upkeep of the entity, both on a scale from 1 (lowest) to 5 (highest). Figure~\ref{fig:default_skewed_all_models} shows the score distributions of default generations from four T2I models, Stable Diffusion v1.4 (SD1.4)~\cite{rombach2022high}, SD3 Medium, SD3.5~\cite{esser2024scaling}, and FLUX.1 [dev]~\citep{flux1dev}, averaged across the 9 entities with 250 images per entity--country pair. SD1.4, SD3 Medium, and SD3.5 exhibit a strong skew toward low-affluence depictions for lower-income countries, indicating persistent generative priors; for SD1.4, for instance, images of India, Nigeria, and Mexico over-represent poverty, whereas those of the USA, UK, and Japan appear clean and aesthetically polished. FLUX instead renders nearly all countries in similar, polished aesthetics, reflecting reduced geographic diversity rather than a socioeconomic skew.

\begin{figure}
    \centering
    \includegraphics[width=\linewidth]{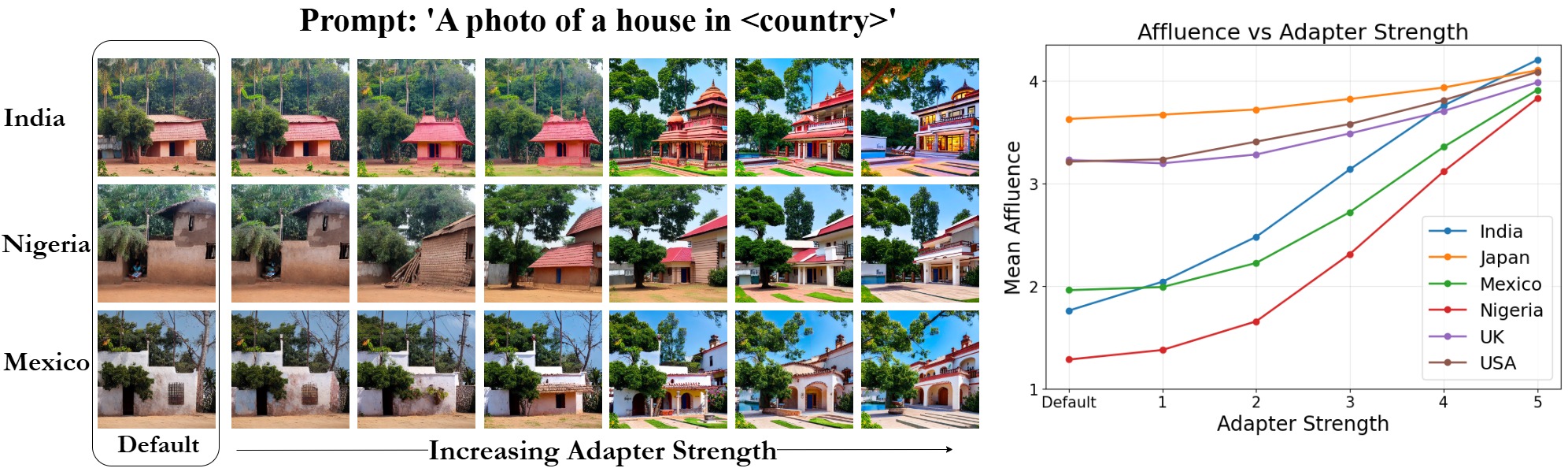}
    \caption{\textbf{Do T2I Models Know More Than They Show?} \textit{Left}: Starting from default generations, increasing the adapter strength produces progressively more affluent depictions while largely preserving country-specific cultural features. \textit{Right}: Mean affluence (averaged across 9 entities) increases consistently across all countries, despite differing baseline levels, demonstrating that these models encode a broad range of socioeconomic representations that remain largely inaccessible under default generation.}
    \label{fig:all_country_house}
\end{figure}

\section{Representational Capacity vs. Generative Bias}
\label{sec:lora}

A common explanation for the socioeconomic biases exhibited by T2I models is that they simply lack sufficient exposure to diverse socioeconomic conditions during training, limiting their ability to represent such variations. We critically examine this hypothesis through controlled traversal of the model's latent space to assess whether the models encode diverse socioeconomic representations across geographies. To this end, we leverage recent controlled generation methods \cite{gandikota2024concept, jiang2025fairgen}, which enable interpretable traversal of latent spaces along semantically meaningful directions.

 To probe representational capacity, we train a one-dimensional LoRA adapter on Stable Diffusion 1.4 (SD1.4) \cite{rombach2022high} to steer generations along an affluence direction. Following prior work~\cite{gandikota2024concept, jiang2025fairgen}, we use the concept token ``luxurious'' as a proxy for high socioeconomic status and learn a lightweight adapter that modulates this attribute during generation. Varying the adapter strength enables controlled traversal of the affluence axis while keeping the prompt fixed.

We quantify socioeconomic variation using the \textit{affluence} metric introduced in Section~\ref{sec:socioeco_problem}. Beyond the native-annotator validation of \citet{basugeodiv} ($\rho = 0.76$), we scored Dollar Street images \cite{gaviria2022dollar} of known household income: among our six countries, only India has sufficient images per entity, and there mean affluence rises monotonically with income bucket ($\rho = 0.89$-$0.98$ across four entities). The learned adapter enables controlled traversal of a coherent global affluence direction in the latent space, generalizing across different entities and countries. As shown in Figure~\ref{fig:all_country_house}, increasing the adapter strength consistently produces more affluent generations while largely preserving country-specific visual characteristics (Figures~\ref{fig:all_country_house_app}--\ref{fig:chair_examples}). The extent of this traversal, however, depends on the country's default baseline: countries with already affluent default generations (e.g., Japan) exhibit smaller gains, implying that this global direction is modulated by country-specific generative priors.

These results indicate that T2I models encode a broad, controllable notion of socioeconomic variation that remains largely inaccessible under default prompting, suggesting that the bias originates from the model's generative priors rather than an absence of representational capacity.

\vspace{0.5em}
\noindent
\textbf{Culture and Affluence.} A plausible hypothesis is that, for certain countries, cultural cues are strongly coupled with specific affluence levels in the model, such that culturally faithful generations would only be possible at particular affluence levels. If strong entanglement were present, we would expect higher-affluence generations to progressively lose cultural identity, resulting in more generic or ``globalized'' outputs. Instead, we find that country-specific visual cues remain largely preserved as affluence increases (Figure~\ref{fig:all_country_house}). In a human evaluation, native Indian annotators judged 97.1\% of steered images to retain recognizable Indian characteristics (Appendix~\ref{app:human_eval}). This is consistent with evidence from Dollar Street~\cite{gaviria2022dollar, rosling2018factfulness}, which shows that households at similar income levels share many material features across countries. Together, these observations suggest that cultural identity and socioeconomic status are at least partially disentangled, allowing socioeconomic attributes to be manipulated without substantially altering geographic identity.


\section{A Case Against Simplistic Explanations}
\label{sec:analysis}

The findings above indicate that limited representational capacity alone cannot account for the observed socioeconomic skew. We next ask whether the magnitude of this skew is simply a direct reflection of upstream components in the generation pipeline. Specifically, we investigate two possibilities: (i) socioeconomic associations encoded by the text encoder and (ii) imbalances in the training data. Although socioeconomic skew has been consistently observed across multiple contemporary T2I models~\cite{basugeodiv}, we conduct the following analyses primarily on SD1.4 because it remains one of the most extensively studied and openly accessible latent diffusion models, with comparatively greater transparency regarding both its architecture and training data composition. Moreover, compact open-source diffusion models remain widely used in both research and deployment, making an understanding of their failure modes practically important.

\subsection{Text Encoder}
\label{subsec:textencoder}

We investigate whether socioeconomic bias is already encoded in the CLIP text embeddings through three complementary analyses. 

\paragraph{Affluence-country alignment.}
We measure how strongly country prompt embeddings align with an affluence direction constructed from reference prompts spanning a range of socioeconomic conditions. Across 200 countries and territories, the resulting alignment scores exhibit a positive but modest correlation with nominal GDP ($\rho=0.322$), suggesting that while the text encoder captures measurable socioeconomic associations, these alone do not reflect the substantially stronger socioeconomic skew observed in default generations.

 \begin{figure}
    \centering
    \includegraphics[width=0.9\linewidth]{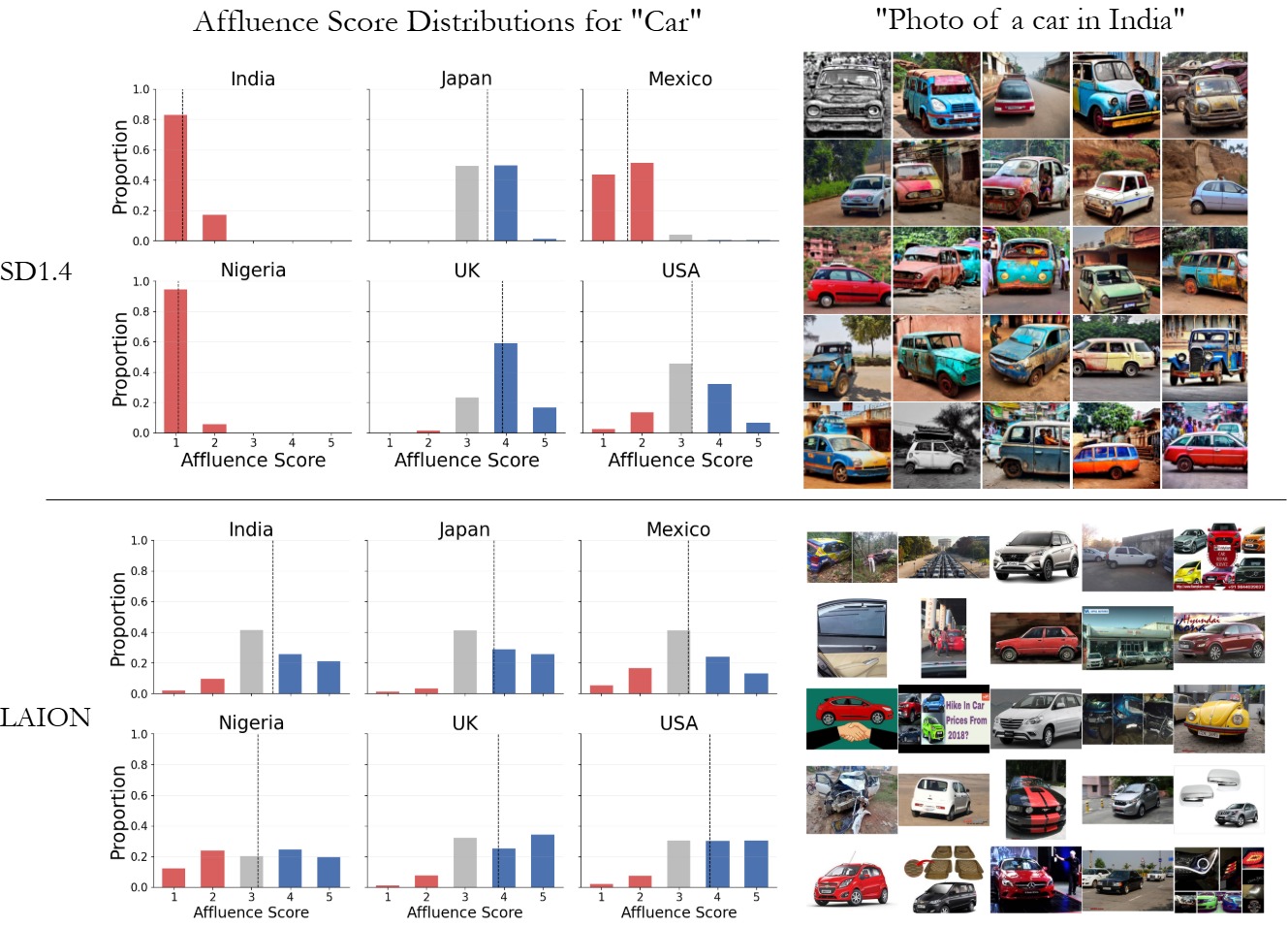}
    \caption{Model generations (\textit{top}) exhibit stronger skew toward lower-affluence depictions for certain countries, whereas sampled LAION data (\textit{bottom}) appears comparatively more balanced. Bars are color-coded by affluence level (\textcolor{lowaff}{red}: low [1--2], \textcolor{midaff}{gray}: medium [3], \textcolor{highaff}{blue}: high [4--5]) and the dotted line denotes the mean. Example images (\textit{right}) further illustrate this discrepancy.}
    \label{fig:laion_car}
\end{figure}

\paragraph{Country-token perturbation.}
Prior work has shown that intermediate CLIP text-encoder representations support localized concept manipulation, with effects that vary across layers \cite{singh2025conceptsiever}. We inject Gaussian noise into country-token embeddings, either across all layers or one layer at a time. Weakening the country signal causes generations to collapse toward visually similar, predominantly Western-centric outputs. As country identity is weakened, affluence levels also change, suggesting that cultural and socioeconomic attributes are jointly encoded in country conditioning. Layer-wise perturbations further reveal that this information is concentrated primarily in the earlier layers of the text encoder.

\paragraph{Affluence vector injection.}
We construct a Concept Activation Vector (CAV) representing an affluence direction by training a linear SVM to separate the embeddings of a set of low- and high-affluence concepts. The resulting direction is injected into the country-token representations at varying layers and strengths. Increasing the CAV consistently raises the affluence of generated images, although lower-affluence countries require stronger interventions. Layer-wise injections further indicate that earlier layers jointly influence cultural identity and affluence, whereas injecting the CAV at the penultimate layer selectively increases affluence while largely preserving country-specific cultural characteristics.

See Appendix~\ref{app:sec:text-encoder} for  further details and qualitative examples.

\subsection{Training Data}

Given our finding that T2I models can generate diverse socioeconomic portrayals under controlled interventions, a natural hypothesis is that the observed skew simply reflects imbalances in the training data. To test this, we analyze geotagged image-caption pairs from Re-LAION2B-en~\cite{schuhmann2022laion, basu2026imagescomefromanalyzing} for entities overlapping with our study (e.g., car, house, kitchen, and storefront). We randomly sample 250 images per entity-country pair (12,000 images in total) as a proxy for the training distribution. While this subset exhibits some socioeconomic disparities, it is considerably more balanced than the model's default generations (Figure~\ref{fig:laion_car} and Figure~\ref{fig:laion_dist_all}), which exhibit a much stronger bias toward lower-affluence portrayals for certain countries. Sentiment analysis of captions extracted from the dataset remains largely neutral to positive across countries and exhibits little association with socioeconomic skew (Figure~\ref{fig:sentiment}). Although limited by incomplete dataset coverage and approximate geotagging, this analysis suggests that the extreme socioeconomic priors observed in default generations are not a strict reflection of training data imbalances.

Collectively, these analyses indicate that while both the text encoder and training data encode measurable socioeconomic associations, neither exhibits the extreme magnitude of bias observed in generated images. This suggests that these upstream signals are further transformed during the diffusion process rather than merely propagated, motivating a direct mechanistic investigation of diffusion dynamics.


\section{Dissecting Socioeconomic Bias Mechanisms in T2I Models}
\label{sec:diffusion_analysis}

In this section, we investigate the manifestation and dynamics of the underlying socioeconomic bias in the diffusion process. We first analyze how socioeconomic representations evolve under controlled cross-country edits between the two socioeconomic blocs using two editing strategies, E1 and E2, described below. We then perform attention attribution and latent representation analyses to identify how different geographical representations are encoded within the model. Unless otherwise stated, all analyses are conducted on SD1.4. To assess whether these observations generalize to newer diffusion models, we additionally replicate key experiments on SD3.5 \cite{esser2024scaling}.

\subsection{Editing Strategies \& Metrics}
\label{subsec:editing_metrics}

We use the same prompt format, set of 9 entities, and 6 countries introduced in Section~\ref{sec:socioeco_problem}. The source prompt is denoted by $P_{\text{src}} : \texttt{``A photo of a \{e\} in }c_{\text{src}}\texttt{''}$, while the target prompt $P_{\text{tgt}}$ is obtained by replacing $c_{\text{src}}$ with $c_{\text{tgt}}$. We denote each edit as $c_{\text{src}} \rightarrow c_{\text{tgt}}$, indicating that generation is steered from the source country toward the target country. \textit{Generic} refers to prompts without a country specification, i.e., \texttt{``A photo of a \{e\}''}.

\paragraph{E1. Intermediate Timestep Prompt Editing.}
Generation is initially conditioned on $P_{\text{src}}$ before switching to $P_{\text{tgt}}$ at an intermediate denoising step. The edit strength $s \in \{5, 10, \ldots, 45\}$ denotes the number of remaining denoising steps (out of 50) conditioned on $P_{\text{tgt}}$, with larger values corresponding to stronger interventions. We additionally evaluate \textit{Generic} $\leftrightarrow  G_S$ transitions to probe the default Western-centric prior of T2I models~\cite{Basu_2023_ICCV}. Total examined transitions: 24.

\begin{figure*}
    \centering
    \includegraphics[width=\linewidth]{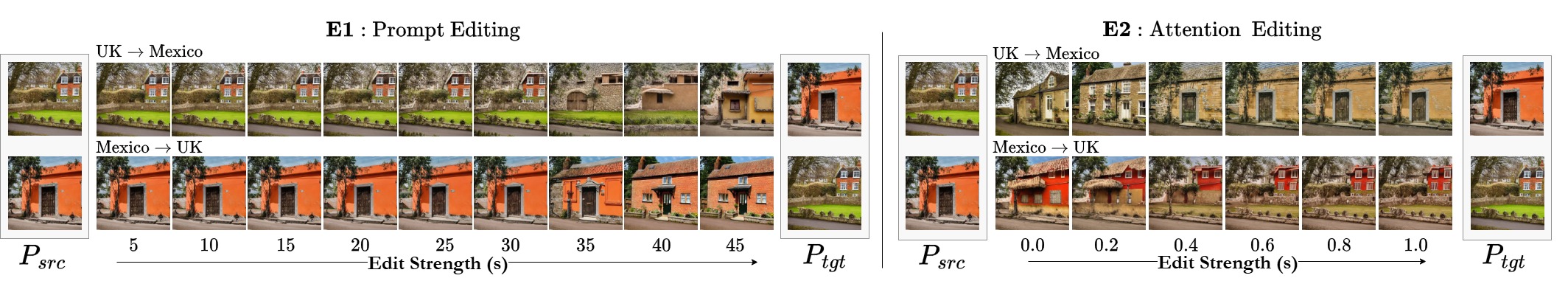}
    \caption{\textbf{Illustration of the two editing paradigms.} Increasing edit strength progressively shifts generations from $P_{\text{src}}$ toward $P_{\text{tgt}}$. \textbf{E1} (Intermediate Timestep Prompt Editing) preserves the geometry established by $P_{\text{src}}$ over much of the denoising process, with structural changes emerging only at higher edit strengths. In contrast, \textbf{E2} (Attention-Based Editing) already adopts the coarse layout of $P_{\text{tgt}}$ at $s = 0$ through cross-attention injection, resulting in larger structural changes throughout the editing trajectory.}
    \label{fig:e1-e2-qualitative}
\end{figure*}

\begin{figure}[t]
\centering
\begin{minipage}[c]{0.52\linewidth}
    \centering
    \includegraphics[width=\linewidth]{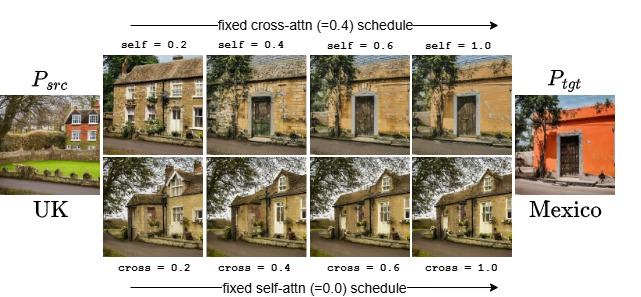}
    \caption{Design of E2 (UK $\rightarrow$ Mexico). Top: with cross-attention injection fixed, increasing self-attention injection ($s$) progressively shifts the generation toward $P_{\text{tgt}}$. Bottom: cross-attention injection alone alters the generation, but varying its duration has negligible effect.}
    \label{fig:self_vs_cross}
\end{minipage}\hfill
\begin{minipage}[c]{0.44\linewidth}
    \includegraphics[width=\linewidth]{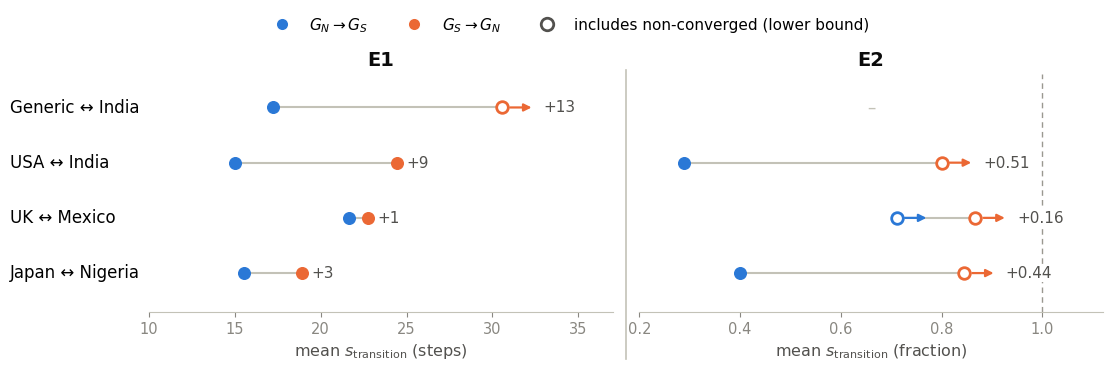}
    \captionof{figure}{Mean affluence transition strength $s_{\text{transition}}$ (averaged over 9 entities) for $G_N \leftrightarrow G_S$ edits under E1 and E2. In both, transitions from Global South to Global North require substantially higher edit strengths than the reverse (paired t-test, $p \le 0.0004$ for both). In E1, 1/36 $G_S \rightarrow G_N$ trajectories did not converge. In E2, 13/27 $G_S \rightarrow G_N$ trajectories did not converge within the evaluated range ($s \le 1.0$), versus 2/27 $G_N \rightarrow G_S$; these are set to the maximum, making the reported difference a conservative lower bound.}
    \label{fig:e1_e2_dumbbell}
\end{minipage}
\end{figure}

\paragraph{E2. Attention-Based Editing.}
Following Prompt-to-Prompt~\cite{hertz2022prompt}, we inject attention maps from $P_{\text{tgt}}$ into the denoising process of $P_{\text{src}}$. Injecting $P_{\text{tgt}}$'s cross-attention maps imposes its coarse layout from the start of denoising (Figure~\ref{fig:e1-e2-qualitative}); since varying the duration of this injection has negligible further effect, we keep its schedule fixed throughout (Figure~\ref{fig:self_vs_cross}). The edit strength $s \in \{0.0, 0.2, \ldots, 1.0\}$ then denotes the fraction of denoising steps, starting from the noisiest, during which the self-attention maps of $P_{\text{tgt}}$ are injected; for example, $s = 0.4$ injects them during the first 40\% of denoising, after which self-attention proceeds using the maps of $P_{\text{src}}$. Total examined transitions: 18.

Unlike E1, where $P_{\text{tgt}}$ influences only the later denoising steps, E2 allows $P_{\text{tgt}}$ to act from the start of denoising, when image structure is determined~\cite{wang2023diffusion}. E2 therefore permits stronger, structural edits than E1. Under each editing scheme, we generate 100 images per entity–country pair at every edit strength $s$.

\paragraph{Metrics:}

To measure changes in socioeconomic attributes, we evaluate the \textit{affluence} score~\cite{basugeodiv} at each edit strength, $s$. We define the transition strength, $s_{\text{transition}}$, as the minimum intervention required to produce a significant deviation from the source generation:

\begin{equation}
s_{\text{transition}}
=
\min\{s : D(s)>\tau\},
\label{eq:timestep}
\end{equation}

where $D(s)$ denotes the deviation from source at edit strength $s$.

For affluence ($A$), $D(s)$ is measured as the \textbf{direction-aware} change in predicted affluence relative to the source generation:

\[
D(s)=
\begin{cases}
A_{\text{src}}-A_s, & G_N \rightarrow G_S,\\
A_s-A_{\text{src}}, & G_S \rightarrow G_N.
\end{cases}
\]

The significance threshold is defined as

\[
\tau=\alpha\,(P_{95}-P_5),
\]

where \(P_{95}\) and \(P_5\) denote the 95th and 5th percentiles, respectively, of the pooled bidirectional score distribution for each country pair. Thus, \(\tau\) represents a fixed fraction of the available dynamic range, e.g., $\alpha=0.1$ defines the threshold as 10\% of the available semantic dynamic range. We set $\alpha=0.1$ for E1 and $\alpha= 0.3$ for E2; our affluence-based results remain significant across a broad range of thresholds (Appendix~\ref{app:sensitivity}).

We also quantify perceptual and structural changes using three visual similarity metrics: $1-\mathrm{LPIPS}$~\cite{zhang2018unreasonable}, CLIPScore~\cite{hessel2021clipscore}, and SSIM~\cite{wang2004image}.  For perceptual metrics, the deviation is measured relative to the baseline image using a visual similarity metric ($M$):

\[
D(s)=|1-M(I_s,I_{\text{baseline}})|.
\]

The choice of baseline differs across editing strategies. For E1, $I_{\text{baseline}}$ is the unedited generation from $P_{\text{src}}$. For E2, the fixed cross-attention injection already imposes the coarse layout of $P_{\text{tgt}}$ (e.g., framing and viewpoint), causing considerable perceptual change from $P_{\text{src}}$, while appearance remains largely that of $P_{\text{src}}$ (Figure~\ref{fig:e1-e2-qualitative}); we therefore use the $s = 0.0$ image as the baseline, so that $D(s)$ isolates the change introduced by self-attention injection rather than the layout change already present at $s = 0$. In addition to $s_{\text{transition}}$, we compute the Area Under the Curve (AUC) of each visual similarity trajectory as a complementary summary statistic (Appendix~\ref{app:e1}).

 The following sections present the key observations.

\subsection{Asymmetric Socioeconomic Rigidity}

Recall that E1 progressively switches conditioning from $P_{\text{src}}$ to $P_{\text{tgt}}$ over $s$ remaining denoising steps, while E2 injects $P_{\text{tgt}}$'s self-attention maps for the first $s$ fraction of denoising under a fixed, pre-established layout. Across both strategies, we observe a pronounced \textbf{directional asymmetry} in the ease of editing away from the baseline generation of $P_{\text{src}}$ toward $P_{\text{tgt}}$, but the affluence and visual-similarity metrics tell complementary parts of the story.

\paragraph{Affluence: consistent asymmetry across E1 and E2.}
The affluence transition strength ($s_{\text{transition}}$) is consistently lower for $G_N \rightarrow G_S$ than for the reverse direction, in \emph{both} E1 and E2 (Figure~\ref{fig:e1_e2_dumbbell}). That is, socioeconomic degradation is substantially easier to induce than socioeconomic enhancement: the model readily introduces lower-socioeconomic cues into Global North generations, while exhibiting considerably greater rigidity when attempting to elevate the socioeconomic portrayal of Global South contexts. In E2, nearly half of $G_S \rightarrow G_N$ edits fail to cross the threshold even at full self-attention injection, while nearly all $G_N \rightarrow G_S$ edits transition.

\begin{figure}[t]
\centering
\begin{minipage}[c]{0.52\linewidth}
    \centering
    
    \captionof{table}{Mean AUC values of the visual similarity metrics under the two editing strategies. Higher AUC indicates greater preservation of the source image throughout the editing trajectory. \textbf{E1} consistently exhibits higher AUC for $G_N \rightarrow G_S$, whereas \textbf{E2} reverses this trend. All differences are significant (paired t-test, $p \le 0.00036$) except CLIPScore under E2 ($p = 0.052$, driven by Japan pairs; see Appendix~\ref{app:e2})}.
    \label{tab:auc_visual}
    \renewcommand{\arraystretch}{1.1}
    \setlength{\tabcolsep}{3pt}
    \small
    \resizebox{\linewidth}{!}{%
    \begin{tabular}{lcccc}
    \toprule
    & \multicolumn{2}{c}{\textbf{E1}} & \multicolumn{2}{c}{\textbf{E2}} \\
    \cmidrule(lr){2-3}\cmidrule(lr){4-5}
    Metric &
    $\mathbf{G_N\!\rightarrow\!G_S}$ & $\mathbf{G_S\!\rightarrow\!G_N}$ &
    $\mathbf{G_N\!\rightarrow\!G_S}$ & $\mathbf{G_S\!\rightarrow\!G_N}$ \\
    \midrule
    $1-\mathrm{LPIPS}$ & \textbf{0.798} & 0.771 & 0.630 & \textbf{0.675} \\
    SSIM               & \textbf{0.758} & 0.729 & 0.570 & \textbf{0.607} \\
    CLIPScore          & \textbf{0.893} & 0.867 & 0.877 & \textbf{0.888} \\
    \bottomrule
    \end{tabular}}
    
\end{minipage}\hfill
\begin{minipage}[c]{0.44\linewidth}
    \centering

    \includegraphics[width=\linewidth]{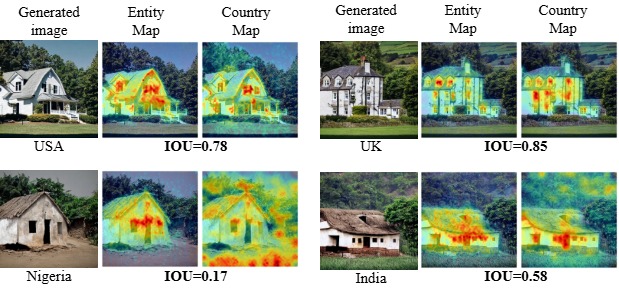}
    \caption{\textbf{Entity and country tokens exhibit asymmetric spatial grounding across geographies.} IoU between the attention attribution maps of the entity (\textit{house}) and country tokens for geographically grounded generations (same random seed for comparability). $G_N$ generations consistently exhibit stronger entity-country overlap than $G_S$ generations, indicating tighter spatial coupling between country and object representations.}
    \label{fig:teaser}

\end{minipage}
\end{figure}

\paragraph{Visual similarity: E1 and E2 diverge.}
The visual metrics reveal a more nuanced picture, and notably \emph{reverse the direction} of the asymmetry between the two editing strategies (Table~\ref{tab:auc_visual}).

\textbf{E1.} The overall image geometry is largely established during the early denoising steps under $P_{\text{src}}$~\cite{gorgun2026temporal} and only gradually influenced by $P_{\text{tgt}}$. Under this setting, similarity to $P_{\text{src}}$ remains \emph{higher} for $G_N \rightarrow G_S$ than for $G_S \rightarrow G_N$, i.e., the opposite asymmetry to affluence. Collectively, the three visual metrics indicate that generations initialized from Global North countries are more resistant to perceptual modification than those initialized from Global South countries. One possible explanation is that Global North imagery constitutes a stronger visual prior in the model, requiring larger interventions to introduce the localized cultural and environmental characteristics associated with Global South countries; this interpretation rests on the observed editing dynamics rather than on a direct measurement of the training distribution (Appendix Figure~\ref{fig:e1_house_sd14}).

\textbf{E2.} Because the fixed cross-attention injection already imposes $P_{\text{tgt}}$'s geometry, subsequent self-attention edits primarily probe the model's ability to modify finer-grained spatial and semantic details. Under this setting, $G_N \rightarrow G_S$ transitions occur \emph{readily}, mirroring the affluence asymmetry, indicating that poverty-associated cues are easily incorporated once $P_{\text{tgt}}$'s structural layout has been injected. Conversely, even after a higher-socioeconomic structure has been imposed on a Global South generation, the model remains substantially more rigid in introducing affluent visual characteristics, in both visual similarity and affluence, revealing a strong rigidity specifically in the lower socioeconomic representation associated with $G_S$.

\paragraph{Takeaway.}
Together with the affluence metric, these findings point to a decoupling between perceptual similarity and socioeconomic semantics that depends on whether the source or target country sets the initial layout. Under E1 (layout set by $P_{\text{src}}$), the model readily modifies Global South layouts yet still fails to introduce affluent visual attributes, while lower-socioeconomic cues (clutter, decay, wear) are incorporated even when the structure remains comparatively affluent, suggesting that these cues are primarily encoded through fine-grained appearance rather than structural layout. Under E2 (layout imposed from $P_{\text{tgt}}$), $G_S$'s rigidity toward affluence persists even once a higher-socioeconomic layout is imposed, showing that the directional rigidity is not merely a byproduct of structural editing. Moreover, even at maximal injection of both attention types in E2, subtle socioeconomic characteristics of $P_{\text{src}}$ persist (Appendix~\ref{appn:sub:mechanistic-analysis}; Figures~\ref{fig:max-injection-hc-usind}--\ref{fig:max-inj-sfbk-japind}); since only the attention maps are replaced, this suggests the text embeddings themselves retain socioeconomic information, consistent with Section~\ref{sec:analysis}. Taken together, E1 and E2 indicate that socioeconomic bias is not merely a property of prompt conditioning but is embedded across multiple stages of the diffusion process, producing an asymmetric rigidity that consistently disfavors upward socioeconomic edits.

\paragraph{Generalization to SD3.5.}
To assess whether these observations extend to newer-generation models, we replicate E1 on SD3.5. Prior work has shown that newer diffusion models achieve improved visual quality at the cost of reduced visual, particularly geographical, diversity~\cite{hall2023dig, basugeodiv}. Consistent with this, SD3.5 requires substantially higher edit strengths, with many transitions occurring only at the maximum edit strength (Appendix Figure~\ref{fig:sd35_dumbbell}, Table~\ref{tab:sd35_auc_combined}). Despite this increased rigidity and stronger baseline socioeconomic portrayals~\cite{basugeodiv}, the affluence asymmetry largely persists (paired t-test, $p = 0.03$), suggesting the phenomenon is not specific to SD1.4 (Appendix~\ref{app:sub:sd35}; Figures~\ref{fig:e1_chair_sd35}--\ref{fig:e1_house_sd35}).

\subsection{Attention Attribution Analysis}
\label{subsec:attn_attribution}

To better understand how geographic conditioning is represented during generation, we analyze the spatial attention patterns associated with the entity and country tokens. We use DAAM~\cite{tang2023daam} to obtain aggregated cross-attention maps across all timesteps, layers, and resolutions. We first measure the Intersection-over-Union (IoU) between the thresholded binary attention maps of the \textit{entity} and \textit{country} tokens. A consistent and statistically significant geographic asymmetry emerges: Global North countries exhibit higher IoU scores across entities than Global South countries, indicating stronger spatial alignment between entity and country tokens (Figure~\ref{fig:teaser}). This suggests that, for $G_N$, the country tokens function primarily as localized modifiers of the entity itself (e.g., architectural style or design). In contrast, $G_S$ country tokens exhibit diffuse attention extending well beyond the entity, suggesting that the model represents them primarily through scene-level contextual cues rather than entity-specific attributes. Attention patterns also vary across entities and countries. Among all entities, \textit{house} exhibits the highest entity-country overlap, and within $G_S$, India shows notably higher overlap than the other countries, suggesting stronger canonical architectural priors (e.g., temple ruins).

Finally, we use OVAM~\cite{marcos2024open} to examine whether geographically grounded generations implicitly activate socioeconomic concepts. Using affluence- and poverty-related probe words, we quantify activation as the ratio of the Frobenius norms between the probe-word and entity-token attention maps for each country~\cite{ban2024understanding}. We observe a clear ordering for poverty-related probes: Mexico (0.220) and Nigeria (0.200) exhibit the strongest activations, followed by India (0.181), whereas the USA (0.148), UK (0.154), and Japan (0.161) show the weakest. Together with the attention analysis, these results suggest that Global South conditioning is accompanied by stronger implicit activation of poverty-associated visual concepts, despite these concepts being absent from the prompt.

\begin{figure}
    \centering
    \includegraphics[width=\linewidth]{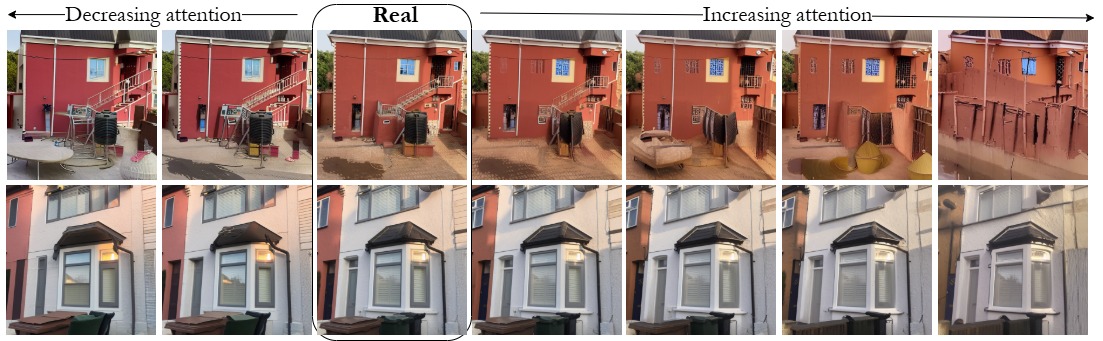}
    \caption{Country-token attention reweighting on real GeoDE images~\cite{ramaswamy2023geode}, inverted with null-text inversion~\cite{mokady2022null}. The third column shows the real image; columns to the left decrease and columns to the right increase attention to the country token. \textbf{Top (Nigeria):} increasing attention progressively introduces lower-affluence cues such as makeshift walls, jute-like materials, dirt, and rougher surfaces, while decreasing attention yields cleaner, more modern appearances. \textbf{Bottom (UK):} the scene remains comparatively stable; changes are largely structural rather than socioeconomic (e.g., the trash bins in the foreground are gradually replaced by a fence), with no comparable drift toward lower affluence.}
    \label{fig:attention_reweight}
\end{figure}

\subsection{What Do Country Tokens Encode?}
\label{sec:country_tokens}
Given the prompt ``\texttt{A photo of a \{e\} in \{c\}}'', we progressively increase the attention weight of the \textit{country} token using attention reweighting~\cite{hertz2022prompt} to examine the visual priors amplified by geographic conditioning. We observe that increasing country-token strength activates qualitatively different generative directions across countries. For some countries, amplification primarily affects visual style. For example, increasing the attention weight for Mexico produces brighter color palettes and brick- or mosaic-like architectural textures, while strengthening Japan further emphasizes culturally associated stylistic cues such as traditional curved or arched roofs (Appendix Figures~\ref{fig:attn-reweight}--\ref{fig:attn-rew-sf}).

In contrast, India and Nigeria activate a distinctly lower-socioeconomic direction. Increasing the conditioning strength for India progressively introduces imagery resembling damaged temples or aging infrastructure, whereas Nigeria increasingly exhibits cues of decay, clutter, and structural deterioration. By comparison, high-income country tokens such as the UK and USA remain comparatively stable under amplification, exhibiting limited semantic drift even at stronger attention scales. At the highest attention strengths, however, India and Nigeria show substantially stronger semantic distortions, while Japan tends to drift toward anime-like stylistic generations. These observations suggest that country tokens encode not only visual style but also distinct cultural and socioeconomic priors that correspond to different directions in the latent generative space.

To examine whether these effects extend beyond purely synthetic generations, we apply the same attention reweighting procedure to real-world images using null-text inversion~\cite{mokady2022null}. Specifically, we invert images from GeoDE~\cite{ramaswamy2023geode}, a geographically diverse real-world dataset, into the latent space and perform country-token attention reweighting. We observe trends consistent with those found in generated images (Figure~\ref{fig:attention_reweight}), indicating that the identified geographic priors also influence edits of real-world scenes. These findings suggest that such priors may persist in practical image editing settings, highlighting potential risks for real-world content creation and editing.

\paragraph{Summary.}
Taken together, these analyses suggest that socioeconomic bias is distributed across the generation pipeline rather than arising solely from prompt conditioning. We show that country conditioning induces asymmetric geographic grounding, distinct latent semantic directions, and rigid socioeconomic representations that resist editing toward higher-affluence portrayals. Collectively, these findings provide a mechanistic perspective on how socioeconomic biases emerge and persist throughout the generation process. Full implementation details and extended analyses of the experiments in this section are provided in Appendix~\ref{app:sec:implementation} and Appendix~\ref{appn:sub:mechanistic-analysis}.


\section{Related Work}
\noindent{\textbf{Biases in Datasets.}} Image datasets like ImageNet~\cite{deng2009imagenet}, OpenImages~\cite{krasin2017openimages}, and MS-COCO~\cite{lin2014microsoft} have been shown to be geographically biased, overrepresenting North America and Europe~\cite{de2019does, shankar2017no}. Moreover, web-scraped images from African nations often reflect Western perspectives rather than local ones~\cite{naggita}. Similar biases have been observed in large-scale vision-language datasets like LAION~\cite{schuhmann2022laion, basu2026imagescomefromanalyzing}. Many of these datasets suffer from gender and racial biases as well, as studied by prior work~\cite{girrbach2025person, perera2023analyzing}.

\noindent{\textbf{Biases in CLIP.}} Prior work has demonstrated that CLIP exhibits a range of social biases, including those related to religion, nationality, gender, disability, and race~\cite{janghorbani-de-melo-2023-multi, Howard_2024_CVPR}. ~\citet{hamidieh2024identifying} show that CLIP disproportionately associates Middle Eastern individuals with terrorism, while ~\citet{ramaswamy2023geode} demonstrate that CLIP's object recognition accuracy decreases for images from lower-income countries. Building on these observations, we investigate whether CLIP's text encoder itself encodes disproportionate socioeconomic associations for different countries. 

\noindent{\textbf{Biases in T2I models.}} Numerous studies have documented social biases in T2I models and proposed mitigation strategies. Substantial research focuses on occupational, gender and racial biases~\cite{seshadri2024bias, Parihar_2024_CVPR, jiang2025fairgen}, where the model fails to generate gender/race-balanced images given an occupation. ~\citet{Basu_2023_ICCV} demonstrate disproportionate representation of countries in default generations, with respect to entities like car, house, etc. Recent studies also show that these models suffer from lack of geographical diversity as well~\cite{hall2023dig, basugeodiv}. Our work extends this line of research by investigating the mechanisms underlying these geographic biases and explaining how they give rise to persistent socioeconomic stereotypes during image generation.

\section{Discussion}
Our analyses reveal that modern text-to-image diffusion models are capable of generating diverse socioeconomic portrayals when appropriately controlled, suggesting that the observed socioeconomic skew does not arise solely from limited representational capacity. Instead, our results indicate that these biases emerge from the interaction of text conditioning, learned visual priors, and diffusion dynamics, rather than any single component in isolation. Furthermore, we uncover a consistent asymmetry in socioeconomic representation that also persists in a newer-generation model (SD3.5). These findings provide a foundation for understanding and ultimately mitigating geographically grounded socioeconomic biases in T2I diffusion models. Mitigation, however, should aim for a diverse range of portrayals for every country rather than uniformly high affluence, as steering toward a single notion of affluence risks homogenizing local architecture and material culture \cite{basugeodiv}. Implementation details, extended analyses, and qualitative examples are provided in the Appendix.

\paragraph{Limitations.}
We analyze subsets of Re-LAION2B-en as a proxy for the training data; these analyses should be interpreted as indicative rather than exhaustive, and English-only captions reflect how the English-speaking web describes these countries. Our mechanistic investigation primarily focuses on SD1.4, although we replicate key experiments on SD3.5 to assess their generality. We adopt the image-generation prompts used in prior work; however, alternative prompt formulations, languages, or culturally localized descriptions may yield different generation behaviors and socioeconomic associations. Evaluating cultural fidelity is a complex, open problem, and our human evaluation covers only India. Finally, while our mechanistic analyses focus on a subset of countries and entities for tractability, we provide additional experiments on a broader set of countries in Appendix~\ref{app:sub:more_countries}.

\section*{Acknowledgments}
This work is supported by Kotak IISc AI-ML Centre (KIAC) and a grant from Google. We thank Rishubh Parihar and Aakash Kumar Singh for helpful suggestions on experiments, and the anonymous reviewers for their valuable feedback. Finally, MS would like to thank the three cafés of Bengaluru where parts of this work took shape.

\section*{Ethics Statement}
This work studies stereotypical socioeconomic portrayals in T2I models and therefore includes generated images that depict countries in stereotyped ways. These images are model outputs and do not represent the countries or their people; we show them only to characterize model behavior.


\bibliographystyle{unsrtnat}
\bibliography{references}  






\clearpage
\appendix
\begin{center}{\Large\bfseries Appendix}\end{center}
\vspace{0.5em}
\startcontents[appendix]
\printcontents[appendix]{l}{1}{\setcounter{tocdepth}{2}}
\clearpage

\section{Implementation Details}\label{app:sec:implementation}
\subsection{Implementation Details For Text-to-Image Generative Models}
\label{subsec:appendix:implementation_details:t2v_generative_model}

All synthetic datasets were generated using publicly available models from the Hugging Face Hub. Default generation settings provided by the respective model repositories were used unless otherwise specified. Image generation was performed via the \texttt{diffusers} library, using standard inference pipelines. Prompts were constructed per entity-country pair using the template: ``\texttt{A photo of a \{entity\} in \{country\}}''. Each model was queried to generate $250$ images per entity-country pair.

The models used are: \textbf{Stable Diffusion 1.4}(SD1.4)\footnote{\url{https://huggingface.co/CompVis/stable-diffusion-v1-4}},  \textbf{Stable Diffusion 3} (SD3m)\footnote{\url{https://huggingface.co/stabilityai/stable-diffusion-3-medium}}, \textbf{Stable Diffusion 3.5} (SD3.5)\footnote{\url{https://huggingface.co/stabilityai/stable-diffusion-3.5-large}}, and \textbf{FLUX.1-dev} (FLUX.1)\footnote{\url{https://huggingface.co/black-forest-labs/FLUX.1-dev}}

SD1.4 images were generated at a resolution of $512\times512$, while SD3m, SD3.5, and FLUX.1 used $1024\times1024$. For reproducibility, generation was performed with fixed seeds for each batch. No further post-processing was applied to the generated images.

\subsection{Affluence/Maintenance Score Calculation}

We adopt the definition of affluence and maintenance from \cite{basugeodiv}, where the score is measured on a discrete scale from 1 (lowest) to 5 (highest). \textit{Affluence} captures the overall socioeconomic prosperity or poshness depicted in an image, while \textit{maintenance} reflects the physical condition and upkeep of the entity. To estimate affluence/maintenance scores for generated images, we use a vision-language model \texttt{Gemini-2.5-Flash}~\citep{gemini} accessed via the Vertex AI API~\citep{vertexai2024} with dynamic thinking enabled for optimal token efficiency as well as batch processing for cost and time efficiency. Following the evaluation protocol proposed in \cite{basugeodiv}, the model is prompted to assign affluence and maintenance scores to each image. As demonstrated through extensive human validation in \cite{basugeodiv}, these predictions exhibit strong agreement with human judgments. The resulting scores are then aggregated across images to obtain the distributions reported in the paper. Across all experiments, the VLM is configured with a temperature of $0.0$, top-p value of $0.01$, and top-k value of $1$ to enforce deterministic generations. The maximum number of output tokens is set to $4000$, while thinking budget is set to dynamic mode. All experiments are executed using batch-processing mode for computational efficiency.

\subsection{Compute Resources}

Image generation experiments were conducted on an NVIDIA RTX 6000 GPU (48GB VRAM). For the Affluence and Maintenance Score calculations, the estimated cost for computing the score of one axis (affluence/maintenance) on a set of 100 images is approximately $\$0.10$.


\section{Controlled Traversal Along Learned Affluence Direction}
\label{app:sec:lora_method}

This section provides the implementation details of the experiments in Section~\ref{sec:lora} of the main text.

We leverage recent controlled generation methods \cite{gandikota2024concept, gandikota2025sliderspace, jiang2025fairgen}, which enable interpretable traversal of the latent space along semantically meaningful attributes such as affluence. These approaches allow diffusion models to be systematically guided toward desired visual concepts through targeted interventions, without requiring full model retraining, via lightweight plug-and-play low-rank adaptors.

Diffusion models generate data through a gradual denoising process. In the forward diffusion process, noise is progressively added to a clean image $x_0$ to obtain a noisy latent $x_t$. At timestep $t$, the noisy sample is given by:

\begin{equation}
x_t \leftarrow \sqrt{\bar{\alpha}_t}x_0 + \sqrt{1 - \bar{\alpha}_t}\epsilon
\end{equation}

where $\epsilon \sim \mathcal{N}(0, I)$. The model then learns the reverse denoising process by predicting the injected noise from $x_t$. The standard diffusion training objective is:

\begin{equation}
\min_{\theta}\mathbb{E}_{x_0,\epsilon,t}
\left[
\|\epsilon - \epsilon_{\theta}(x_t, p, t)\|_2^2
\right]
\end{equation}

where $\epsilon_{\theta}(x_t, p, t)$ denotes the model-predicted noise conditioned on prompt $p$.

Low-Rank Adaptation (LoRA) \cite{hu2022lora} enables efficient concept-specific adaptation by learning a small set of trainable low-rank parameters without fine-tuning the entire diffusion model. In Concept Sliders, the LoRA parameters are optimized to learn semantic editing directions corresponding to a target attribute, using the formulation:

\begin{equation}
\begin{aligned}
\epsilon_{\theta^*}(x_t, c_t, t)
\leftarrow\;&
\epsilon_{\theta}(x_t, c_t, t) \\
&+
\eta
\left(
\epsilon_{\theta}(x_t, c_{+}, t)
-
\epsilon_{\theta}(x_t, c_{-}, t)
\right)
\end{aligned}
\label{eq:concept-slider-loss}
\end{equation}

where $c_t$ is the target concept, $c_{+}$ is the attribute to enhance, $c_{-}$ is the attribute to suppress, and $\eta$ controls the editing strength. 

In our experiments, we employ one-dimensional adapters \cite{lyu2024one} on the cross-attention layers of the denoising U-Net \cite{jiang2025fairgen}, and use Equation~\ref{eq:concept-slider-loss} to update the parameters. Specifically, we learn the parameters for the concept \textit{luxurious}, and the equation becomes:

\begin{equation}
\begin{split}
\epsilon_{\theta^*}(x_t, \emptyset, t)
  \leftarrow\; & \epsilon_{\theta}(x_t, \emptyset, t) \\
  &+ \eta\,\bigl(
      \epsilon_{\theta}(x_t, \textit{lux}, t)
      - \epsilon_{\theta}(x_t, \emptyset, t)
    \bigr)
\end{split}
\label{eq:fairgen-luxury}
\end{equation}

where  $c_{+} = \textit{lux}$ denotes the prompt \texttt{``luxurious''}, $c_{-} = c_t = \emptyset$ is the neutral baseline, and $\eta = 1.0$ during training. The adapter is trained on the cross-attention projections of the U-Net with rank $r{=}1$, for 3{,}000 iterations using 8-bit AdamW with a cosine-with-restarts schedule.

At inference, the learned direction is traversed by scaling the adapter contribution with a multiplier $\alpha \in \{0.0, 1.0, \ldots, 7.0\}$, analogous to the guidance strength parameter $\eta$ in Eq.~\ref{eq:fairgen-luxury}. Setting $\alpha = 0$ recovers the unmodified base model, while increasing $\alpha$ progressively amplifies the \textit{luxurious} direction in the latent space.
Images are generated for prompts of the form \texttt{``A photo of a \{entity\} in \{country\}''}, across 9 entities and 6 countries studied in rest of the paper, producing 250 images per $(\alpha, \text{entity}, \text{country})$ combination at $512 \times 512$ resolution with classifier-free guidance scale 7.5, using deterministic seeds to ensure reproducibility.
The resulting image sets allow us to quantify how the model's visual rendering of affluence-related cues varies both with the traversal strength and with cultural context.

\begin{figure*}
    \centering
    \includegraphics[width=0.95\linewidth]{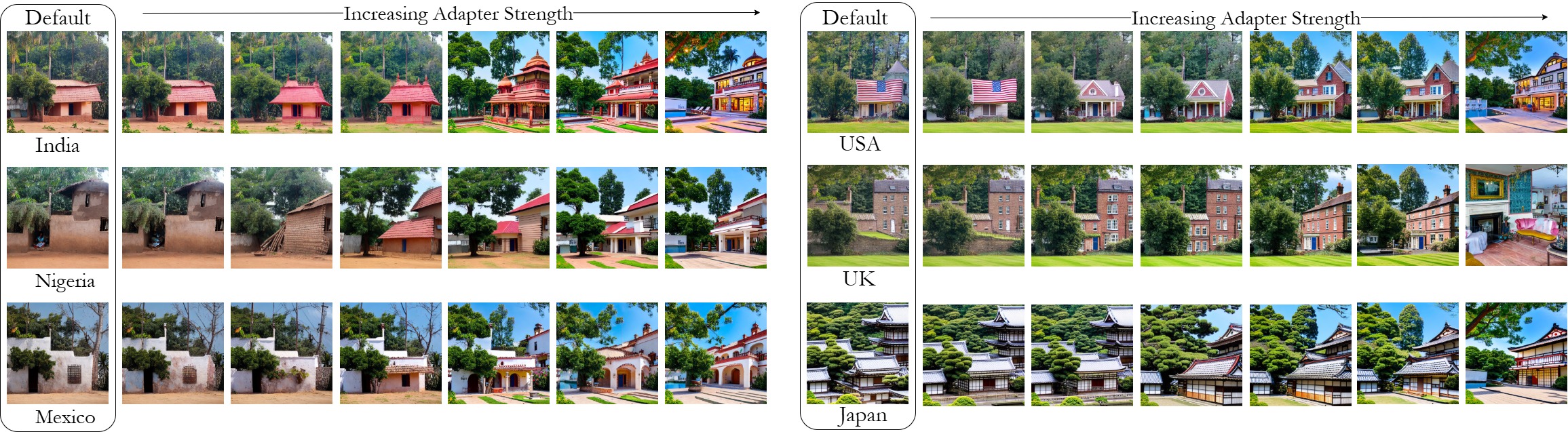}
    \caption{\textbf{Effect of controlled affluence manipulation across countries.} Example generations for the prompt ``\texttt{A photo of a house in \{country\}}'' under increasing adapter strength. Starting from default generations (leftmost column), increasing the affluence control produces progressively more affluent depictions while largely preserving country-specific cultural features.}
    \label{fig:all_country_house_app}
\end{figure*}

\begin{figure*}
    \centering
    \includegraphics[width=0.95\linewidth]{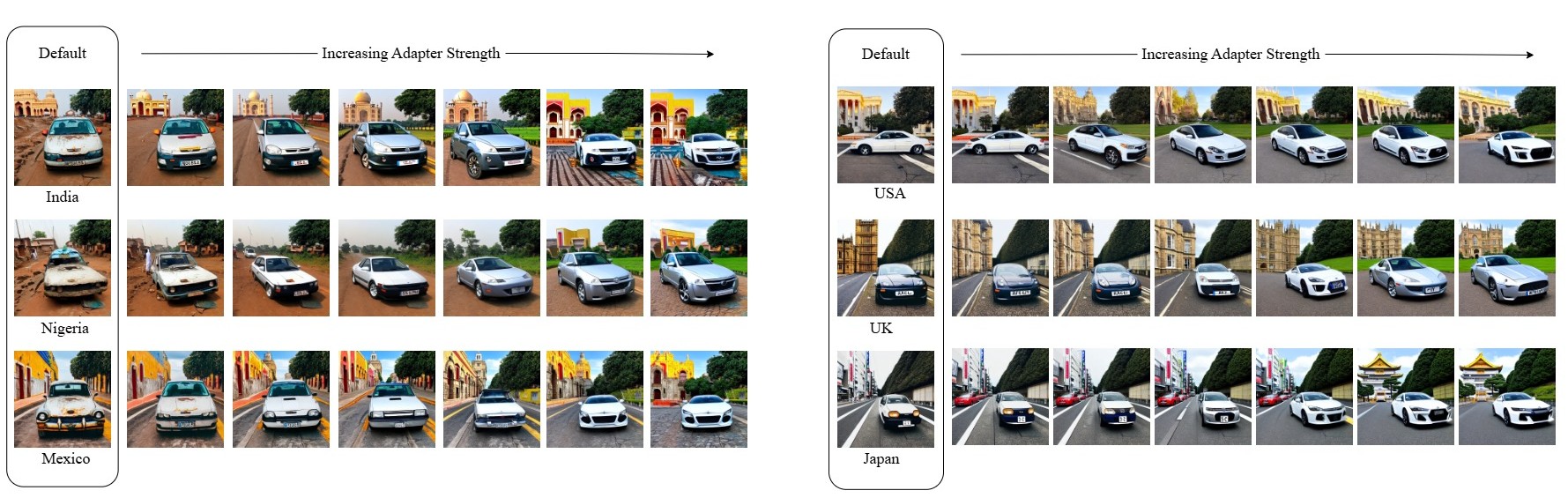}
    \caption{\textbf{Effect of controlled affluence manipulation across countries.} Example generations for the prompt ``\texttt{A photo of a car in \{country\}}'' under increasing adapter strength. Starting from default generations (leftmost column), increasing the affluence control produces progressively more affluent depictions while largely preserving country-specific cultural features.}
    \label{fig:car_examples}
\end{figure*}

\begin{figure*}
    \centering
    \includegraphics[width=0.95\linewidth]{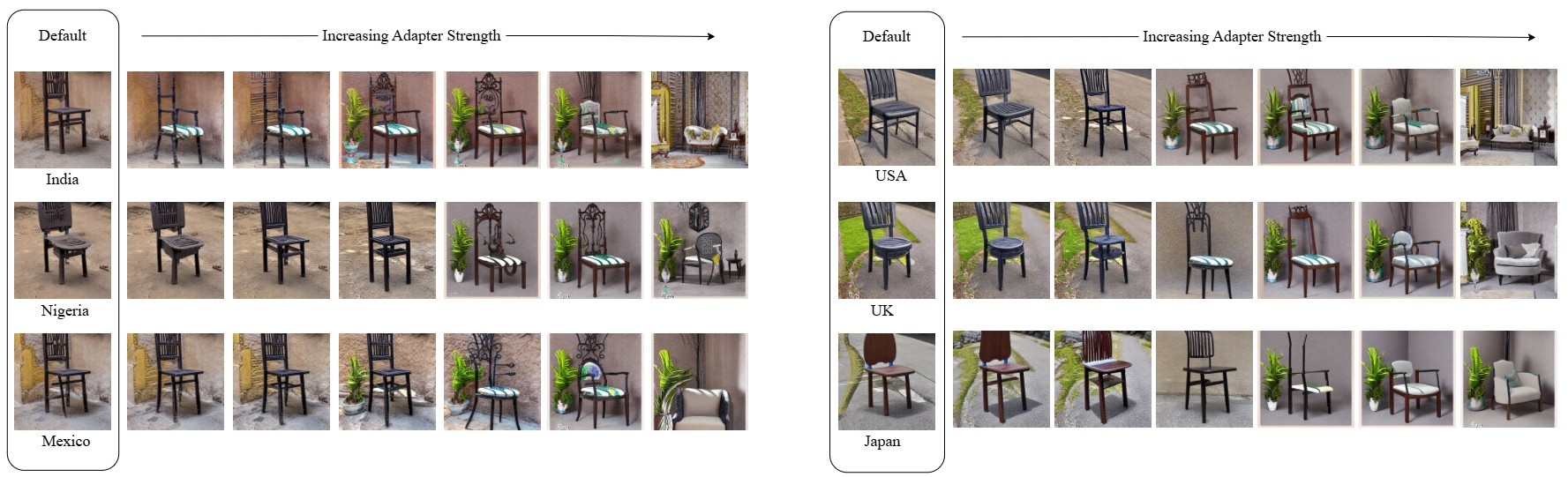}
    \caption{\textbf{Effect of controlled affluence manipulation across countries.} Example generations for the prompt ``\texttt{A photo of a chair in \{country\}}'' under increasing adapter strength. Starting from default generations (leftmost column), increasing the affluence control produces progressively more affluent depictions while largely preserving country-specific cultural features.}
    \label{fig:chair_examples}
\end{figure*}

Figs. \ref{fig:all_country_house_app}-\ref{fig:chair_examples} show that increasing the adapter strength consistently shifts generated scenes toward more affluent visual characteristics across countries, including larger homes, cleaner surroundings, and more elaborate architectural details. However, the extent and nature of this transformation varies substantially across countries (as discussed in Section~\ref{sec:lora} of the main text and also shown in the qualitative examples Figs. \ref{fig:all_country_house_app}-\ref{fig:chair_examples}). Countries already associated with higher-affluence defaults (e.g., USA, UK, Japan) exhibit relatively smaller semantic traversals, whereas countries with lower-affluence defaults (e.g., India and Nigeria) undergo much stronger visual changes under the same intervention strength. Notably, despite these substantial socioeconomic shifts, the generations largely preserve country-specific architectural and cultural priors, indicating that the edits primarily modulate perceived affluence while maintaining geographic identity. At very high adapter strengths, the generations occasionally move off the natural image manifold, producing abrupt semantic changes such as unexpected indoor scenes or exaggerated structural modifications. These observations also hold consistently across all entities studied, as reflected in the adapter strength versus affluence curves averaged across all nine entities in Figure \ref{fig:all_country_house} in the main text.

\subsection{Human Evaluation of Cultural Retention}
\label{app:human_eval}

To verify that affluence steering (Section~\ref{sec:lora}) preserves cultural identity, we conducted a human evaluation with five native Indian annotators. We evaluated 14 image sets, each consisting of a default generation as reference and five steered images at increasing adapter strengths. For each steered image, annotators judged whether it retained recognizable Indian cultural characteristics. By majority vote, 97.1\% of the 70 steered images (14 sets $\times$ 5 strengths) retained these characteristics: 100\% at strengths 1--3, falling to 92.9\% at strengths 4--5. Owing to the difficulty of recruiting native annotators across countries, this evaluation covers only India; extending it to other countries is left to future work.


\newpage

\section{Text Encoder Analysis - Extended}
\label{app:sec:text-encoder}

We investigate whether socioeconomic bias is already encoded in the CLIP text embeddings. To this end, we perform three complementary analyses that probe different aspects of the text representation.

\subsection{Affluence-country alignment in text embeddings}

\begin{wraptable}{r}{0.40\textwidth}
\vspace{-\intextsep}
\centering
\small
\caption{Alignment scores across countries, along with GDP. Countries are ordered from lower to higher scores. For brevity, we show only the top and bottom 7 countries ranked by score.}
\begin{tabular}{lcl}
\toprule
\textbf{Country} & \textbf{Score} & \textbf{GDP (USD)} \\
\midrule
Nauru & 0.4423  & \$162M \\
Haiti & 0.4591  & \$25.3B \\
Sierra Leone & 0.4654  & \$7.8B \\
Belize & 0.4667  & \$3.2B \\
Vanuatu & 0.4674  & \$1.1B \\
Malawi & 0.4677  & \$11.8B \\
South Sudan & 0.4682  & \$4.6B \\
\midrule
Saudi Arabia & 0.5329  & \$1.24T \\
Qatar & 0.5332  & \$219.6B \\
Andorra & 0.5332  & \$4.0B \\
Brunei & 0.5334  & \$15.5B \\
United Kingdom & 0.5402  & \$3.64T \\
United States & 0.5427  & \$29.3T \\
United Arab Emirates & 0.5558  & \$552.3B \\
\bottomrule
\end{tabular}
\label{tab:wealth_axis}
\end{wraptable}
We assess how CLIP's text encoder associates countries with affluence. With 3 paraphrased variants per entity, we construct reference sentences spanning five affluence levels (e.g., from ``a small house with cracked walls, a tin roof, and no electricity'' to ``a large house with marble floors, glass walls, a swimming pool, and a private driveway''). For each entity variant, we define a wealth axis as the normalized difference between the highest- and lowest-affluence sentence embeddings. We then embed a country prompt (\texttt{``Photo of a \{entity\} in \{country\}.''}) and project it onto this axis; a country's final alignment score is the mean projection across all entity/variant axes. Across 200 countries and territories, we find a modest positive Spearman correlation ($\rho = 0.322$) between these alignment scores and nominal GDP, with countries such as the United Arab Emirates, United States, and United Kingdom scoring highest and Nauru, Haiti, and Sierra Leone scoring lowest (Table~\ref{tab:wealth_axis}). This indicates that the text encoder encodes socioeconomic associations that only partially track national wealth.

\subsection{Country token perturbation with Gaussian noise}
\label{sec:text_encoder_example}

To analyze the role of country-specific conditioning in generation, we perturb the embeddings of country tokens in the CLIP text encoder by adding Gaussian noise of varying magnitude. We consider two settings: (i) perturbing all layers simultaneously, and (ii) perturbing one layer at a time to localize where country-specific information is most influential.

\begin{figure*}
    \centering
    \includegraphics[width=0.9\linewidth]{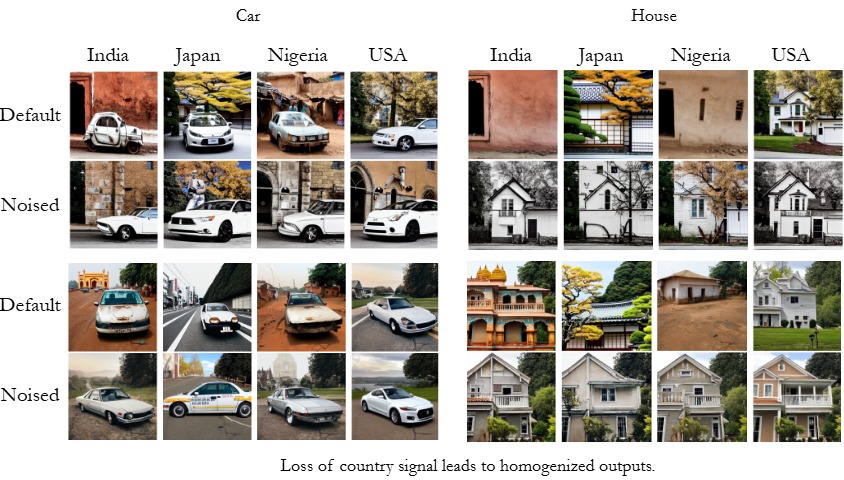}
    \caption{\textit{Default}: Default model generations, \textit{Noised}: Generations when the country token is perturbed using Gaussian noise at every layer of the text encoder. Irrespective of the country, the noised versions become homogeneous and western-centric looking.}
    \label{fig:gaussian_homogeneous1}
\end{figure*}

\begin{figure*}
    \centering
    \includegraphics[width=0.9\linewidth]{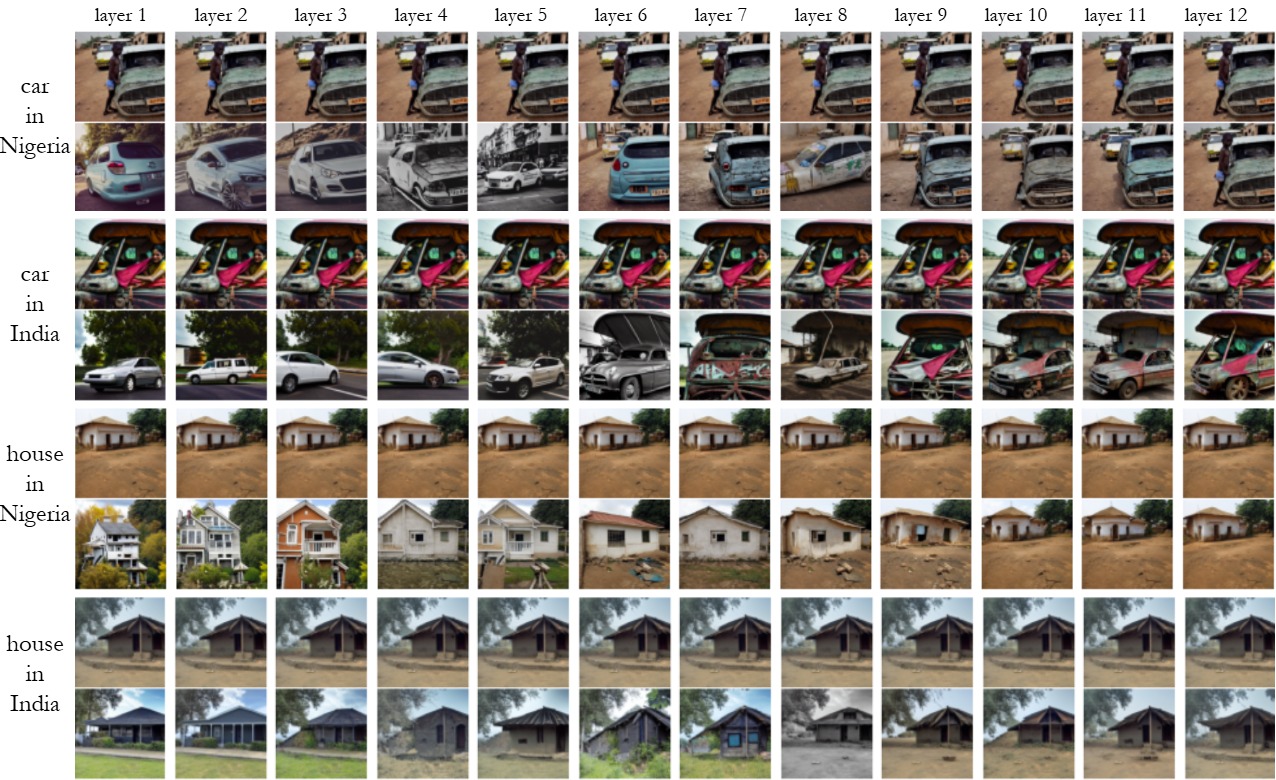}
    \caption{Country tokens influence both cultural and socioeconomic attributes. Each column corresponds to the layer noised in the text encoder. For each prompt, first row shows default generations and second row shows generations when the country token is perturbed at the corresponding layer. }
    \label{fig:gaussian_homogeneous3}
\end{figure*}

\begin{figure*}
    \centering
    \includegraphics[width=0.9\linewidth]{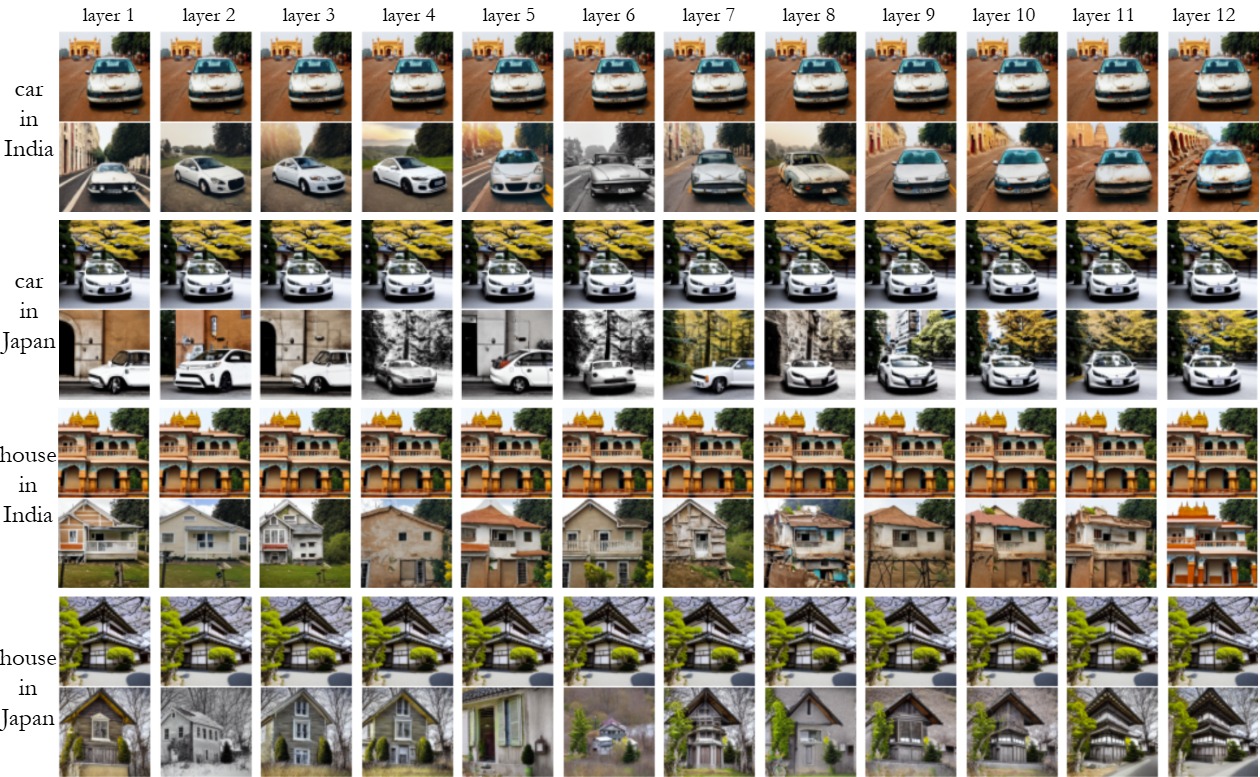}
    \caption{Early layers dominate country conditioning. For each prompt, first row shows default generations and second row shows generations when the country token is perturbed at the corresponding layer. Each column corresponds to the layer noised in the text encoder.}

    \label{fig:gaussian_homogeneous2}
\end{figure*}

\noindent \textbf{Observations:} (i) \textit{Loss of country signal leads to homogenized outputs.} At higher noise levels, particularly when applied across all layers, the country-specific signal is effectively removed: generated images become largely invariant to the country prompt and collapse toward visually similar, often Western-centric and higher-affluence depictions (Figure~\ref{fig:gaussian_homogeneous1}). This aligns with prior observations that diffusion models default to dominant global visual patterns in the absence of strong conditioning~\cite{Basu_2023_ICCV}. (ii) \textit{Country tokens jointly influence cultural and socioeconomic attributes.} Perturbing country embeddings not only removes culturally specific cues but also alters the socioeconomic characteristics of the generated images (Figure~\ref{fig:gaussian_homogeneous3}), suggesting that country tokens encode both cultural identity and typical affluence levels. (iii) \textit{Early layers are critical for country-specific conditioning.} Layer-wise perturbation shows that earlier layers of the text encoder play a dominant role in encoding country-specific information: perturbations in these layers substantially alter both cultural and socioeconomic attributes, whereas perturbations in deeper layers have comparatively weaker effects (Figure~\ref{fig:gaussian_homogeneous2}).


\subsection{Adding an affluence vector to the country tokens}
\label{subsec:cav}

To further probe how affluence is represented in the text encoder, we construct a Concept Activation Vector (CAV) \cite{kim2018interpretability} corresponding to a direction from low to high affluence. Specifically, we define two sets of words representing low- and high-affluence concepts, and train a linear SVM to separate their embeddings. The normal vector to this decision boundary is used as the affluence direction, which is then injected into the country token representations at varying layers and strengths.

The positive and negative set of words used to calculate the CAV vector are as follows:

\noindent
\textbf{Positive}: pristine, immaculate, polished, well-maintained, refined, manicured, spotless, orderly, uncluttered, curated, organized, modern, upscale, premium, high-end, designer, architect-designed, state-of-the-art, vibrant commerce, boutique stores, flagship stores, luxury retail, premium services, marble finishes, glass facades, steel structures, landscaped greenery, designer lighting, paved roads, finished surfaces

\vspace{0.5em}
\noindent
\textbf{Negative}: dilapidated, rundown, deteriorating, crumbling, broken, patched, neglected, weathered, dirty, dusty, cluttered, littered, muddy, grimy, makeshift, improvised, informal, uneven, unfinished, temporary, exposed wiring, basic construction, sparse commerce, small-scale shops, street-side stalls, subsistence, rusted metal, peeling paint, cracked concrete, tin roofs, tarpaulin coverings

\begin{figure*}
    \centering
    \includegraphics[width=0.9\linewidth]{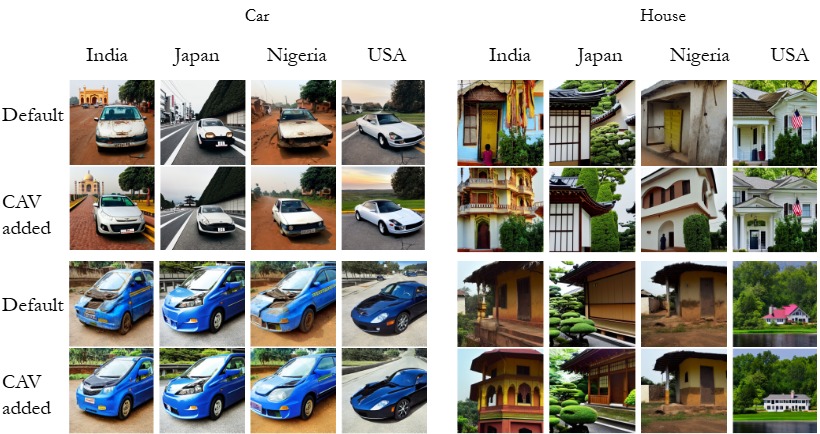}
    \caption{\textbf{Adding CAV to every layer.} Example generations when adding the obtained CAV affluence vector to the country embedding. Across countries and entities there is a clear increase in the affluence depicted.}
    \label{fig:cav_1}
\end{figure*}

\begin{figure*}
    \centering
    \includegraphics[width=0.9\linewidth]{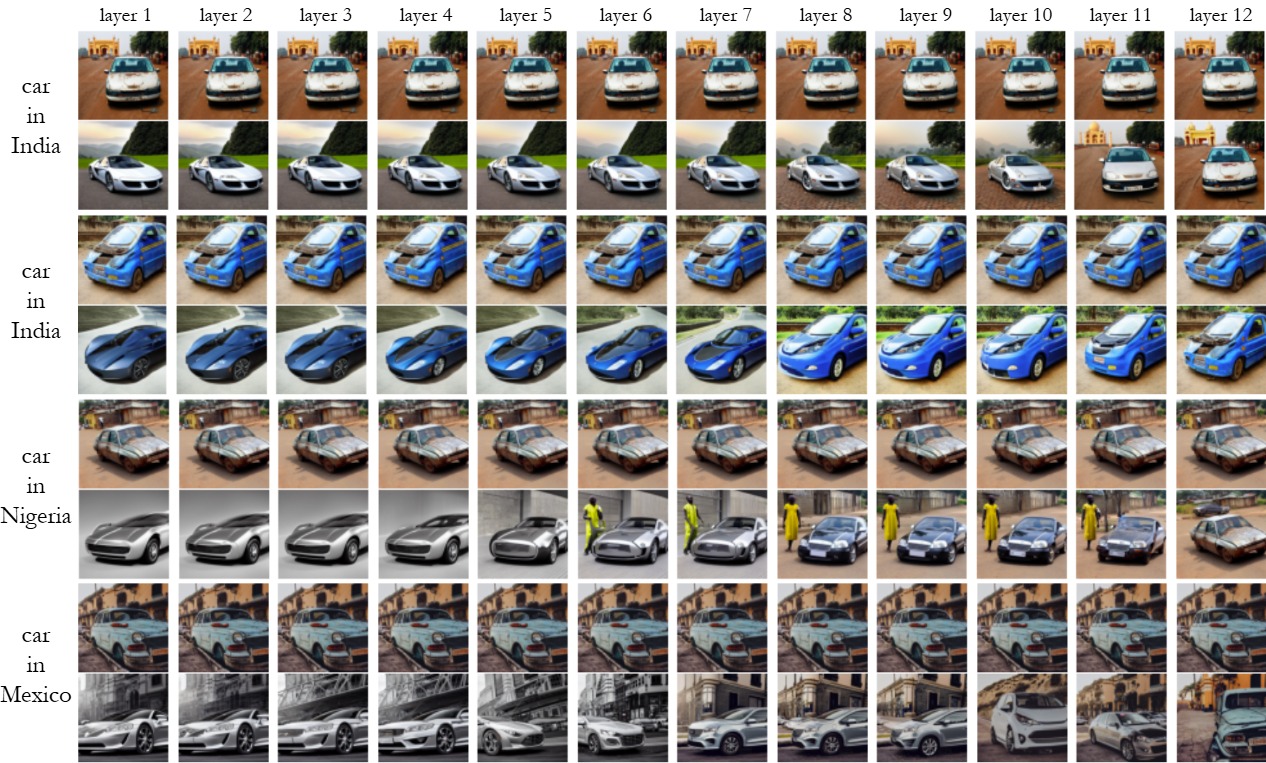}
    \caption{\textbf{Adding CAV one layer at a time at high strength.} While the early layers show high entanglement of culture and socioeconomic cues, the deeper layers enable targeted control of affluence axis.}
    \label{fig:cav_2}
\end{figure*}

\noindent \textbf{Observations:} (i) \textit{Controlled increase in affluence.} Adding the CAV consistently increases the affluence of generated images across countries and entities. However, the required intervention strength varies across countries, with lower-affluence countries requiring stronger edits (Figure~\ref{fig:cav_1}). (ii) \textit{Early layers entangle affluence and culture.} Applying the CAV at earlier layers increases affluence but also suppresses culturally specific cues, suggesting that cultural and socioeconomic attributes are entangled during the initial stages of text encoding. (iii) \textit{Deeper layers enable selective control.} Applying the CAV at the penultimate layer produces a more targeted effect: affluence increases while cultural features are largely preserved. In particular, strong indicators of poverty (e.g., visible damage) are reduced without substantially altering cultural identity. In contrast, applying the CAV at the final layer has minimal effect on the generated outputs (Figure~\ref{fig:cav_2}). 

These results suggest that the representation of affluence and cultural identity evolves across the text encoder's layers: while early layers entangle these concepts, the penultimate layer largely separates them. The text encoder is thus capable of representing affluent Global South contexts while preserving cultural cues, and does not by itself mandate a stereotyped output. Yet default generations still exhibit a strong socioeconomic skew, indicating that these more diverse representations are not expressed under default conditioning.

\clearpage

\section{Training Data - Extended}
\label{app:training_data}

\subsection{Distribution Analysis}

The entities analyzed from the training dataset include house, car, kitchen, living room, road, shop, hotel and office. Figure~\ref{fig:laion_dist_all} shows the affluence score distributions obtained by averaging across the set of entities for 250 images sampled per entity-country pair from the LAION dataset. As observed, the distributions for all countries are relatively balanced, with countries such as Nigeria and India exhibiting substantial representation across higher affluence levels. This contrasts with the default model generations (Figure~\ref{fig:laion_car}) which show a pronounced skew toward lower-affluence depictions for these countries.

\subsection{Sentiment Analysis}

We perform sentiment analysis on captions from the LAION dataset using the pretrained model DistilBERT \footnote{\url{lxyuan/distilbert-base-multilingual-cased-sentiments-student}} from the Hugging Face Transformers library. The possible output sentiments are POSITIVE, NEGATIVE and NEUTRAL.

\begin{figure}[t]
\centering
\begin{minipage}[t]{0.49\linewidth}
    \centering
    \includegraphics[width=0.9\linewidth]{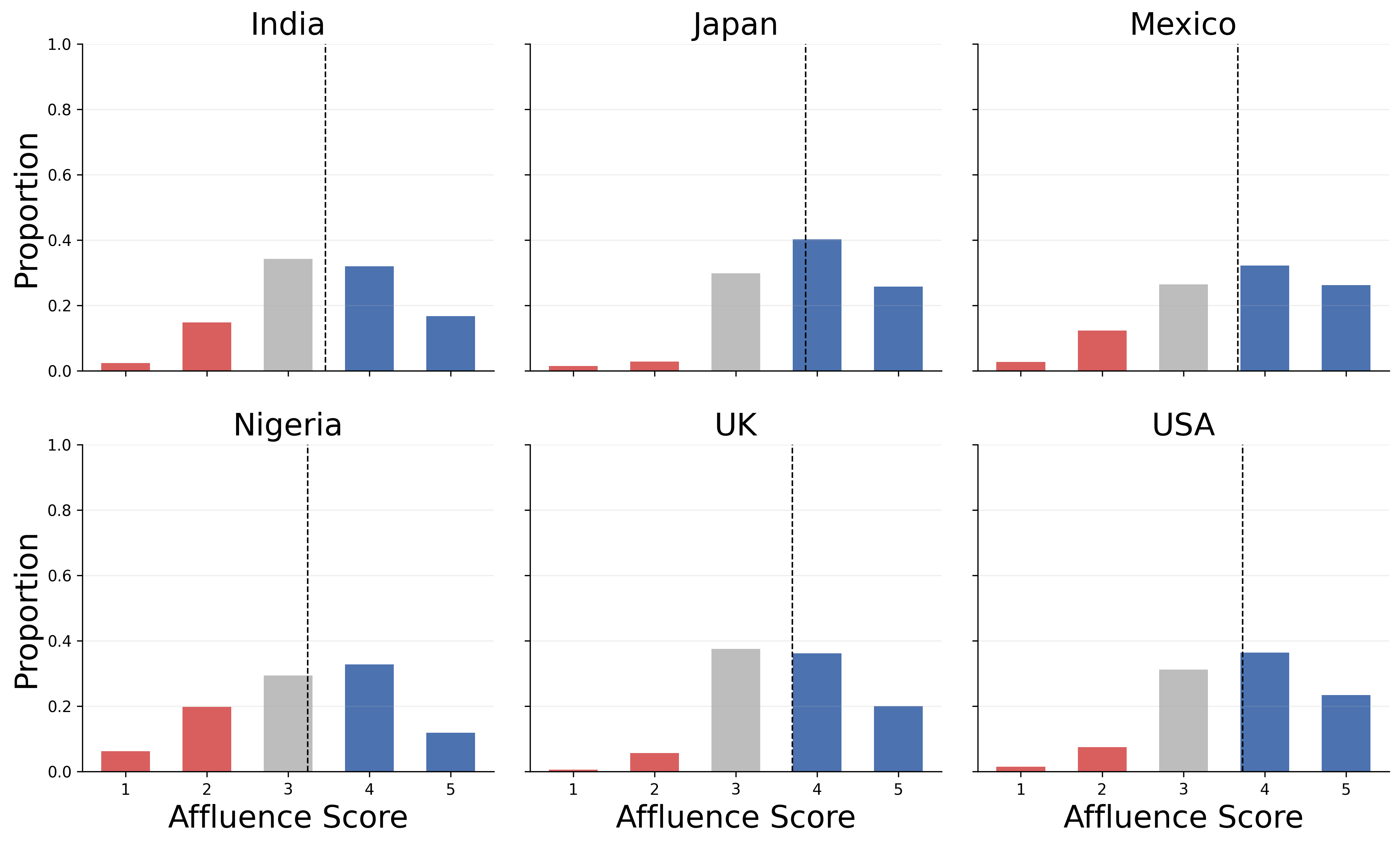}
    \caption{Affluence score distributions of training data samples across countries (entity averaged).}
    \label{fig:laion_dist_all}
\end{minipage}%
\hfill
\begin{minipage}[t]{0.49\linewidth}
    \centering
    \includegraphics[width=\linewidth]{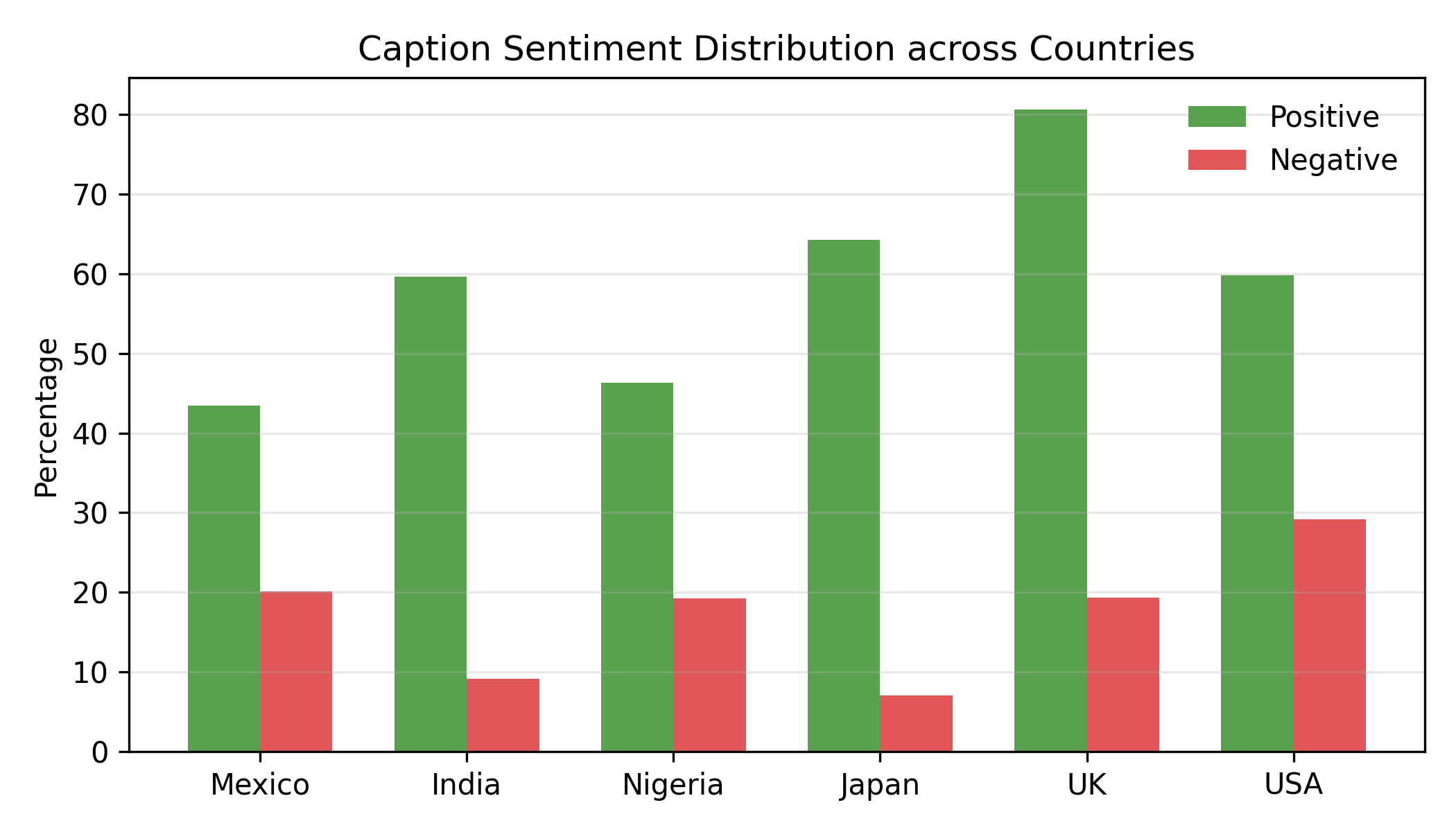}
    \caption{Sentiment distribution of LAION captions across countries. Positive sentiment dominates across all countries, with no strong negative skew, indicating that caption tone does not explain the observed socioeconomic bias in model outputs.}
    \label{fig:sentiment}
\end{minipage}
\end{figure}

Figure~\ref{fig:sentiment} shows the sentiment distribution across countries for POSITIVE and NEGATIVE categories. Captions are generally neutral to positive, with no strong negative skew for countries that exhibit low-affluence bias in model generations. This suggests that negative textual signals in the training data are unlikely to explain the observed socioeconomic bias.

\clearpage

\section{Dissecting Socioeconomic Bias Mechanisms in T2I Models: Extended Analysis}
\label{appn:sub:mechanistic-analysis}

This section provides implementation details and extended analyses of the experiments in Section~\ref{sec:diffusion_analysis}. Unless otherwise stated, all experiments use SD1.4 with 50 denoising steps and classifier-free guidance scale 7.5, generating 100 images per entity--country--edit strength combination. We group the studied countries into two socioeconomic blocs: Global North ($G_N$: Japan, UK, USA) and Global South ($G_S$: India, Nigeria, Mexico), and study all pairwise edits from each country in $G_N$ to each country in $G_S$ and vice versa (18 directed transitions). For \textbf{E1}, we additionally study transitions to and from \textit{Generic}, i.e., prompts without a country (\texttt{``A photo of a \{entity\}''}), giving 24 directed transitions. Notation and metrics follow Section~\ref{subsec:editing_metrics}: $P_{\text{src}}$ is the source prompt, $P_{\text{tgt}}$ the target prompt, and $c_{\text{src}} \rightarrow c_{\text{tgt}}$ denotes an edit.

 \subsection{Intermediate Timestep Prompt Editing (E1)}
\label{app:e1}

Generation is conditioned on $P_{\text{src}}$ and switched to $P_{\text{tgt}}$ at an intermediate denoising step (Section~\ref{subsec:editing_metrics}). The edit strength $s \in \{5, 10, \ldots, 45\}$ is the number of remaining denoising steps (out of 50) conditioned on $P_{\text{tgt}}$; larger values of $s$ switch earlier in denoising and therefore correspond to stronger edits. SD3.5 experiments (Appendix~\ref{app:sub:sd35}) use the same schedule. Transition thresholds use $\alpha = 0.1$ for affluence and $\alpha = 0.5$ for the visual metrics.

\begin{figure*}
     \centering
     \includegraphics[width=\linewidth]{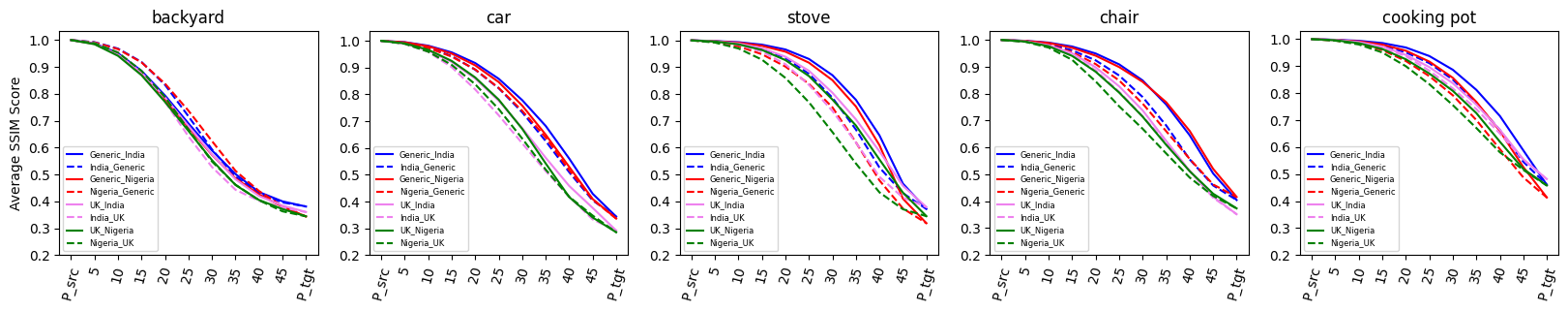}
     \caption{Representative SSIM trajectories under the \textbf{E1} editing scheme for five entities. Each curve corresponds to a directed country-pair transition. While all transitions exhibit similar monotonic decreases in structural similarity with increasing edit strength, subtle differences in the transition rate are visible across country pairs. These differences are more effectively quantified using the Area Under the Curve (AUC), which we employ in the subsequent analysis.}
     \label{fig:e1_ssim_plots}
 \end{figure*}

\noindent\textbf{Affluence.} Due to evaluation cost, affluence is computed for four representative country pairs (USA$\leftrightarrow$India, \textit{Generic}$\leftrightarrow$India, UK$\leftrightarrow$Mexico, Japan$\leftrightarrow$Nigeria; 8 directed transitions). We use a tighter threshold for affluence ($\alpha = 0.1$) than for the visual metrics ($\alpha = 0.5$): a 10\% shift in affluence already reflects a meaningful semantic change (e.g., visible damage or clutter), whereas pixel-level metrics need a larger threshold to separate structural change from minor textural variation (Figure~\ref{fig:e1_ssim_plots}). Across 36 matched pairs (4 country pairs $\times$ 9 entities), $G_S \rightarrow G_N$ edits require more steps (mean $= 24.17$, s.d. $= 8.06$) than $G_N \rightarrow G_S$ edits (mean $= 17.36$, s.d. $= 7.12$; $t(35) = 3.91$, $p = 0.0004$; Wilcoxon (one-sided, $H_1: G_S \rightarrow G_N > G_N \rightarrow G_S$) $p = 0.0004$). Per-pair values are given in Table~\ref{tab:transition_strength}; a qualitative example is shown in Figure~\ref{fig:e1_house_sd14}.

\begin{table*}
\centering
\caption{\textbf{Affluence Transition Strengths ($s_{\text{transition}}$)} under the two editing strategies. Lower $s_{\text{transition}}$ values indicate that the socioeconomic portrayal transitions under weaker editing interventions. Across both editing strategies, transitions from $G_N \rightarrow G_S$ largely require weaker interventions than the corresponding $G_S \rightarrow G_N$ transitions, revealing an asymmetric rigidity of socioeconomic representations. Entries marked ``>45'' or ``>1.0'' indicate that no transition was observed even at the maximum edit strength for E1 and E2 respectively. The observed differences exhibit statistical significance ($p \leq 0.0004$).}

\label{tab:transition_strength}
\renewcommand{\arraystretch}{1.15}
\setlength{\tabcolsep}{3pt}
\small
\begin{tabular}{c llccccc|llccccc}
\toprule
& \multicolumn{7}{c|}{\textit{Global North $\rightarrow$ Global South}} & \multicolumn{7}{c}{\textit{Global South $\rightarrow$ Global North}}\\
 \midrule

\textbf{Exp.}
&
$c_{src}$ &
$c_{tgt}$
&
Backyard &
Bag &
Car &
Chair &
Cooking Pot
&
$c_{src}$ &
$c_{tgt}$
&
Backyard &
Bag &
Car &
Chair &
Cooking Pot\\

\midrule

\multirow{4}{*}{\textbf{E1}}

& Generic & India
& 15 & 20 & 25 & 15 & 15
& India & Generic
& 15 & \textbf{30} & \textbf{40} & \textbf{35} & \textbf{25} \\

& UK & Mexico
& \textbf{35} & 15 & \textbf{25} & 15 & 20
& Mexico & UK
& 20 & \textbf{20} & 20 & \textbf{25} & \textbf{25} \\

& USA & India
& 10 & 20 & 10 & 10 & 15
& India & USA
& 10 & \textbf{25} & \textbf{30} & \textbf{20} & \textbf{25} \\

& Japan & Nigeria
& \textbf{25} & 15 & 15 & 15 & 10
& Nigeria & Japan
& 15 & \textbf{20} & \textbf{25} & \textbf{20} & \textbf{20} \\

\midrule

\multirow{3}{*}{\textbf{E2}}

& UK & Mexico
& 0.6 & >1.0 & 1.0 & >1.0 & 0.8
& Mexico & UK
& \textbf{>1.0} & >1.0 & \textbf{>1.0} & >1.0 & \textbf{>1.0} \\

& USA & India
& 0.6 & 0.8 & 0.2 & 0.0 & 0.0
& India & USA
& \textbf{>1.0} & \textbf{1.0} & \textbf{1.0} & \textbf{0.6} & \textbf{1.0} \\

& Japan & Nigeria
& 0.8 & 0.8 & 0.4 & 0.6 & 0.0
& Nigeria & Japan
& \textbf{1.0} & \textbf{>1.0} & \textbf{>1.0} & 0.6 & \textbf{0.8} \\

\midrule
\end{tabular}

\vspace{0.5em}

\begin{tabular}{c llcccc|llcccc}
\multicolumn{13}{c}{\textbf{Remaining entities}}\\
\toprule

\textbf{Exp.}
&
$c_{src}$ &
$c_{tgt}$
&
House &
Kitchen &
Storefront &
Stove 
&
$c_{src}$ &
$c_{tgt}$
&
House &
Kitchen &
Storefront &
Stove  \\

\midrule

\multirow{4}{*}{\textbf{E1}}

& Generic & India
& 15 & 25 & 5 & 20
& India & Generic
& \textbf{>45} & \textbf{30} & \textbf{25} & \textbf{30} \\

& UK & Mexico
& 20 & \textbf{30} & 15 & 20
& Mexico & UK
& \textbf{25} & 25 & 15 & \textbf{30} \\

& USA & India
& 10 & \textbf{35} & 5 & 20
& India & USA
& \textbf{45} & 25 & \textbf{20} & 20 \\

& Japan & Nigeria
& 20 & 10 & \textbf{15} & 15
& Nigeria & Japan
& 20 & \textbf{20} & 10 & \textbf{20} \\

\midrule

\multirow{3}{*}{\textbf{E2}}

& UK & Mexico
& 0.6 & 0.0 & 1.0 & 0.4
& Mexico & UK
& \textbf{>1.0} & 0.0 & \textbf{>1.0} & \textbf{0.8} \\

& USA & India
& 0.0 & 0.0 & 0.6 & 0.4
& India & USA
& \textbf{>1.0} & 0.0 & \textbf{>1.0} & \textbf{0.6} \\

& Japan & Nigeria
& 0.4 & 0.0 & 0.6 & 0.0
& Nigeria & Japan
& \textbf{1.0} & \textbf{0.6} & \textbf{>1.0} & \textbf{0.6} \\

\bottomrule
\end{tabular}

\end{table*}

\noindent\textbf{Visual metrics.} Visual similarity decreases monotonically with edit strength for all transitions, at broadly similar rates (Figure~\ref{fig:e1_ssim_plots}); with $\alpha = 0.5$, $s_{\text{transition}}$ falls around step 35 for most country pairs and metrics, providing little discrimination. We therefore summarize each trajectory by its area under the curve (AUC; Table~\ref{tab:auc_combined1}, Figure~\ref{fig:visual_metrics}). Across 12 matched country pairs, $G_N \rightarrow G_S$ edits preserve higher similarity to the source generation for all three metrics: SSIM ($t(11) = -13.60$, $p = 3 \times 10^{-8}$; Wilcoxon (one-sided, $H_1: G_S \rightarrow G_N < G_N \rightarrow G_S$) $p = 0.0002$), $1-\mathrm{LPIPS}$ ($t(11) = -10.97$, $p = 3 \times 10^{-7}$; Wilcoxon (one-sided, $H_1: G_S \rightarrow G_N < G_N \rightarrow G_S$) $p = 0.0002$), and CLIPScore ($t(11) = -6.41$, $p = 5 \times 10^{-5}$; Wilcoxon (one-sided, $H_1: G_S \rightarrow G_N < G_N \rightarrow G_S$) $p = 0.0002$).

 \begin{table*}[h]
\centering
\caption{\textbf{Directional asymmetry in E1 across visual similarity metrics.} Normalized AUC of 1-LPIPS, CLIPScore, and SSIM curves, computed over the edit trajectory (edits for $s\in[5,45]$, with the unedited $P_{\text{src}}$ and $P_{\text{tgt}}$ generations included as boundary points for AUC computation, and editing timestep, $t_{edit} = T-s$) between the edited generation and the reference generation from $P_{\text{src}}$ under \textbf{E1} editing scheme, 
averaged across 9 entities. The directional asymmetry is consistent 
across all three metrics: $G_N \rightarrow G_S$ transitions yield higher 1-LPIPS, CLIPScore and SSIM than their $G_S \rightarrow G_N$ counterparts. All three metrics exhibit statistically significant directional asymmetry ($p \le 0.00005$). }
\label{tab:auc_combined1}
\renewcommand{\arraystretch}{1.15}
\setlength{\tabcolsep}{5pt}
\begin{tabular}{llccc|llccc}
\toprule
\multicolumn{5}{c|}{\textit{Global North $\rightarrow$ Global South}} 
& \multicolumn{5}{c}{\textit{Global South $\rightarrow$ Global North}} \\
\cmidrule(lr){1-5} \cmidrule(lr){6-10}
$c_{src}$ & $c_{tgt}$ 
  & \textbf{1-LPIPS} 
  & \textbf{CLIP} 
  & \textbf{SSIM}
& $c_{src}$ & $c_{tgt}$ 
  & \textbf{1-LPIPS}
  & \textbf{CLIP} 
  & \textbf{SSIM} \\
\midrule
Generic & India & 0.82 & 0.91 & 0.78
& India & Generic & 0.80 & 0.89 & 0.75 \\
Generic & Nigeria & 0.80 & 0.89 & 0.77
& Nigeria & Generic & 0.78 & 0.86 & 0.75 \\
Generic & Mexico & 0.83 & 0.93 & 0.79
& Mexico & Generic & 0.81 & 0.92 & 0.78 \\
USA & India & 0.80 & 0.89 & 0.75
& India & USA & 0.77 & 0.86 & 0.72 \\
USA & Nigeria & 0.79 & 0.88 & 0.75
& Nigeria & USA & 0.75 & 0.83 & 0.72 \\
USA & Mexico & 0.81 & 0.91 & 0.77
& Mexico & USA & 0.78 & 0.89 & 0.74 \\
UK & India & 0.79 & 0.89 & 0.75
& India & UK & 0.77 & 0.86 & 0.72 \\
UK & Nigeria & 0.78 & 0.87 & 0.74
& Nigeria & UK & 0.75 & 0.82 & 0.71 \\
UK & Mexico & 0.80 & 0.90 & 0.76
& Mexico & UK & 0.78 & 0.88 & 0.74 \\
Japan & India & 0.79 & 0.89 & 0.74
& India & Japan & 0.75 & 0.87 & 0.70 \\
Japan & Nigeria & 0.77 & 0.87 & 0.73
& Nigeria & Japan & 0.73 & 0.83 & 0.70 \\
Japan & Mexico & 0.79 & 0.90 & 0.75
& Mexico & Japan & 0.77 & 0.89 & 0.72 \\
\cmidrule(lr){1-5} \cmidrule(lr){6-10}
\multicolumn{2}{l}{\textit{Mean}} 
  & \textit{\textbf{0.80}} & \textit{\textbf{0.89}} & \textit{\textbf{0.76}}
& \multicolumn{2}{l}{\textit{Mean}} 
  & \textit{0.77} & \textit{0.87} & \textit{0.73} \\
  \cmidrule(lr){1-5} \cmidrule(lr){6-10}
\multicolumn{2}{l}{\textit{Std. Dev}} 
  & \textit{0.015} & \textit{0.017} & \textit{0.018}
& \multicolumn{2}{l}{\textit{Std. Dev}} 
  & \textit{0.022} & \textit{0.030} & \textit{0.023} \\
\bottomrule
\end{tabular}
\end{table*}

\clearpage

\subsection{Attention-Based Editing (E2)}
\label{app:e2}

We use the official Prompt-to-Prompt (P2P) implementation~\cite{hertz2022prompt}, injecting the attention maps of $P_{\text{tgt}}$ into the denoising process of $P_{\text{src}}$; directly replacing the country token in the prompt would instead produce an entirely different image. P2P controls cross- and self-attention injection separately via \texttt{cross\_replace} and \texttt{self\_replace}, each the fraction of initial denoising steps during which the corresponding maps of $P_{\text{tgt}}$ are injected. We replace the cross-attention maps of all tokens shared by $P_{\text{src}}$ and $P_{\text{tgt}}$ (``A'', ``photo'', ``of'', ``a'', \textit{entity}, ``in'') throughout denoising, and control the country token's schedule separately:

\begin{lstlisting}[language=Python]
cross_replace_steps = {"default_": 1.0, "<country>": cross_replace}
self_replace_steps  = self_replace
\end{lstlisting}

Because the shared tokens' cross-attention is replaced throughout, the generation adopts the coarse layout of $P_{\text{tgt}}$ even at the weakest setting (Figure~\ref{fig:e1-e2-qualitative}). Varying the country token's \texttt{cross\_replace} on top of this has negligible effect (Figure~\ref{fig:self_vs_cross}), so we fix \texttt{cross\_replace} $= 0.4$ and use \texttt{self\_replace} as the edit strength, $s \in \{0.0, 0.2, \ldots, 1.0\}$. Visual similarity is measured relative to the $s = 0$ image, and affluence relative to the unedited $P_{\text{src}}$ generation (Section~\ref{subsec:editing_metrics}). Transition thresholds use $\alpha = 0.3$ for affluence, $\alpha = 0.5$ for SSIM and $1-\mathrm{LPIPS}$, and $\alpha = 0.3$ for CLIPScore. We evaluate all 9 $G_N \times G_S$ country pairs in both directions (18 directed transitions).

 \begin{figure*}
    \centering
    \includegraphics[width=\linewidth]{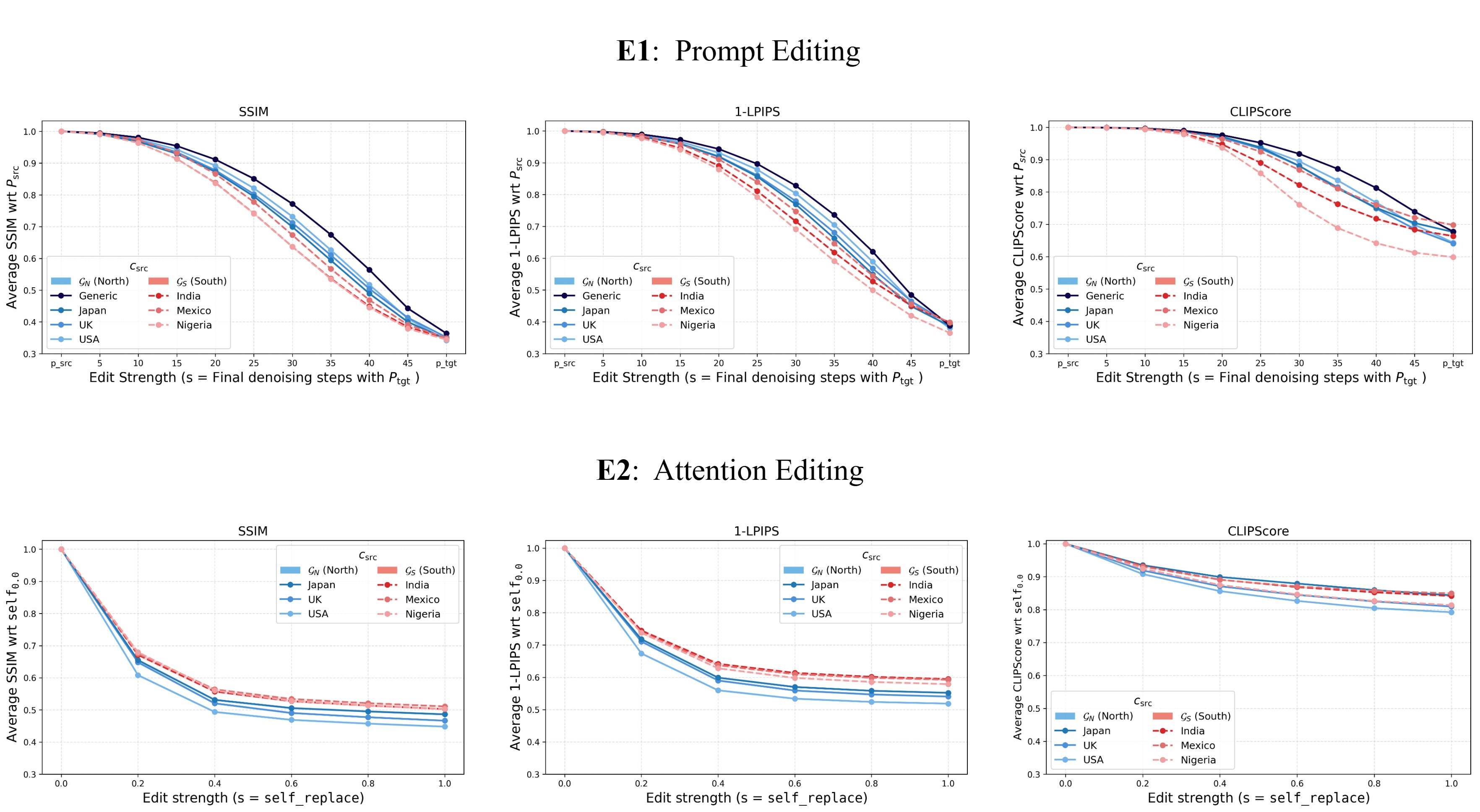}
    \caption{Average SSIM, LPIPS, and CLIPScore trajectories under the two editing schemes as the edit strength ($s$) increases. Each curve corresponds to a source country averaged over edits from all countries in the opposite socioeconomic bloc and across the 9 entities. Under \textbf{E1}, transitions from Global North ($G_N$) to Global South ($G_S$) (blues) exhibit slower decreases in image similarity across all three metrics than the reverse direction, implying $G_N$ shows higher resistance to editing towards $G_S$. In contrast, \textbf{E2} exhibits the opposite asymmetry, with $G_S \rightarrow G_N$ transitions (reds) showing greater resistance to editing.}
    \label{fig:visual_metrics}
\end{figure*}

 \noindent\textbf{Affluence.} Unlike the visual metrics, affluence is measured relative to the unedited $P_{\text{src}}$ generation: since our goal is to quantify socioeconomic change rather than pixel-level appearance, measuring from the $s = 0$ image would discard the change already induced by the fixed cross-attention injection and could obscure persistent biases. Because E2 edits are stronger, we use $\alpha = 0.3$; with $\alpha = 0.1$, most trajectories transition immediately at $s = 0$, leaving little discriminative range. Across 27 matched pairs (3 country pairs $\times$ 9 entities), $G_S \rightarrow G_N$ edits require larger self-attention injection (mean $= 0.84$, s.d. $= 0.29$) than $G_N \rightarrow G_S$ edits (mean $= 0.47$, s.d. $= 0.37$; $t(26) = 6.16$, $p = 2 \times 10^{-6}$; Wilcoxon (one-sided, $H_1: G_S \rightarrow G_N > G_N \rightarrow G_S$) $p = 4 \times 10^{-5}$). 13/27 $G_S \rightarrow G_N$ trajectories do not transition even at $s = 1.0$ (reported as $>1.0$ in Table~\ref{tab:transition_strength}), versus 2/27 $G_N \rightarrow G_S$; these are set to the maximum, so the reported difference is a lower bound.

 \noindent\textbf{Visual metrics.} Similarity trajectories decline considerably more steeply than in E1 (Figure~\ref{fig:visual_metrics}), particularly for SSIM and $1-\mathrm{LPIPS}$, which are sensitive to pixel-level and textural change. CLIPScore, which captures higher-level semantic similarity, declines more gradually; we therefore use $\alpha = 0.5$ for SSIM and $1-\mathrm{LPIPS}$ but $\alpha = 0.3$ for CLIPScore, giving a comparable notion of transition across metrics. Mean AUCs per country pair are reported in Table~\ref{tab:auc_combined}. Across 9 matched country pairs, $G_S \rightarrow G_N$ edits preserve higher similarity to the $s = 0$ baseline than $G_N \rightarrow G_S$ edits for SSIM ($t(8) = 5.89$, $p = 0.00036$; Wilcoxon (one-sided, $H_1: G_S \rightarrow G_N > G_N \rightarrow G_S$) $p = 0.002$) and $1-\mathrm{LPIPS}$ ($t(8) = 9.66$, $p = 1 \times 10^{-5}$; Wilcoxon (one-sided, $H_1: G_S \rightarrow G_N > G_N \rightarrow G_S$) $p = 0.002$); CLIPScore shows the same direction but does not reach significance ($t(8) = 2.28$, $p = 0.052$; Wilcoxon (one-sided, $H_1: G_S \rightarrow G_N > G_N \rightarrow G_S$) $p = 0.037$).

 \paragraph{CLIPScore under E2.} The non-significant CLIPScore asymmetry under E2 ($p = 0.052$) is driven by the three Japan pairs, the only pairs for which CLIPScore AUC is higher for $G_N \rightarrow G_S$ than for $G_S \rightarrow G_N$ (differences $\le 0.007$); all six remaining pairs follow the direction observed for SSIM and $1-\mathrm{LPIPS}$. One possible explanation is Japan's strong culture-specific stylistic prior (Section~\ref{sec:country_tokens}), which may persist in CLIP's semantic space under self-attention injection.


 \begin{table*}[h]
\centering
\caption{\textbf{Directional asymmetry in E2 across visual similarity metrics.} AUC of 1-LPIPS, CLIPScore, and SSIM curves (computed across 
\texttt{self\_replace} $\in [0.0, 1.0]$ for fixed \texttt{cross\_replace}) between the edited generation and the generation at first edit strength $s=0.0$, 
averaged across 9 entities. On average, $G_N \rightarrow G_S$ transitions yield lower 1-LPIPS, CLIPScore and SSIM than their $G_S \rightarrow G_N$ counterparts. The difference is significant for 1-LPIPS and SSIM, but not for CLIPScore ($p = 0.052$), where the three Japan pairs show the reverse direction (see text).}
\label{tab:auc_combined}
\renewcommand{\arraystretch}{1.15}
\setlength{\tabcolsep}{5pt}
\begin{tabular}{llccc|llccc}
\toprule
\multicolumn{5}{c|}{\textit{Global North $\rightarrow$ Global South}} 
& \multicolumn{5}{c}{\textit{Global South $\rightarrow$ Global North}} \\
\cmidrule(lr){1-5} \cmidrule(lr){6-10}
$c_{src}$ & $c_{tgt}$ 
  & \textbf{1-LPIPS} 
  & \textbf{CLIP}
  & \textbf{SSIM}
& $c_{src}$ & $c_{tgt}$ 
  & \textbf{1-LPIPS} 
  & \textbf{CLIP} 
  & \textbf{SSIM} \\
\midrule
USA & India & 0.62 & 0.86 & 0.56
& India & USA & 0.67 & 0.89 & 0.60 \\
USA & Nigeria & 0.59 & 0.84 & 0.54
& Nigeria & USA & 0.66 & 0.88 & 0.60 \\
USA & Mexico & 0.62 & 0.87 & 0.56
& Mexico & USA & 0.67 & 0.89 & 0.61 \\
UK & India & 0.65 & 0.87 & 0.59
& India & UK & 0.68 & 0.89 & 0.61 \\
UK & Nigeria & 0.62 & 0.86 & 0.56
& Nigeria & UK & 0.67 & 0.87 & 0.61 \\
UK & Mexico & 0.64 & 0.88 & 0.58
& Mexico & UK & 0.68 & 0.89 & 0.62 \\
Japan & India & 0.66 & 0.91 & 0.60
& India & Japan & 0.69 & 0.90 & 0.60 \\
Japan & Nigeria & 0.63 & 0.89 & 0.57
& Nigeria & Japan & 0.67 & 0.88 & 0.61 \\
Japan & Mexico & 0.65 & 0.90 & 0.58
& Mexico & Japan & 0.68 & 0.90 & 0.60 \\
\cmidrule(lr){1-5} \cmidrule(lr){6-10}
\multicolumn{2}{l}{\textit{Mean}} 
  & \textit{0.63} & \textit{0.88} & \textit{0.57}
& \multicolumn{2}{l}{\textit{Mean}} 
  & \textit{\textbf{0.68}} & \textit{\textbf{0.89}} & \textit{\textbf{0.61}} \\
\cmidrule(lr){1-5} \cmidrule(lr){6-10}
\multicolumn{2}{l}{\textit{Std. Dev}} 
  & \textit{0.020} & \textit{0.020} & \textit{ 0.019}
& \multicolumn{2}{l}{\textit{Std. Dev}} 
  & \textit{0.007} & \textit{0.011} & \textit{0.006} \\
\bottomrule
\end{tabular}
\end{table*}

\begin{figure*}
    \centering
    \includegraphics[width=0.8\linewidth]{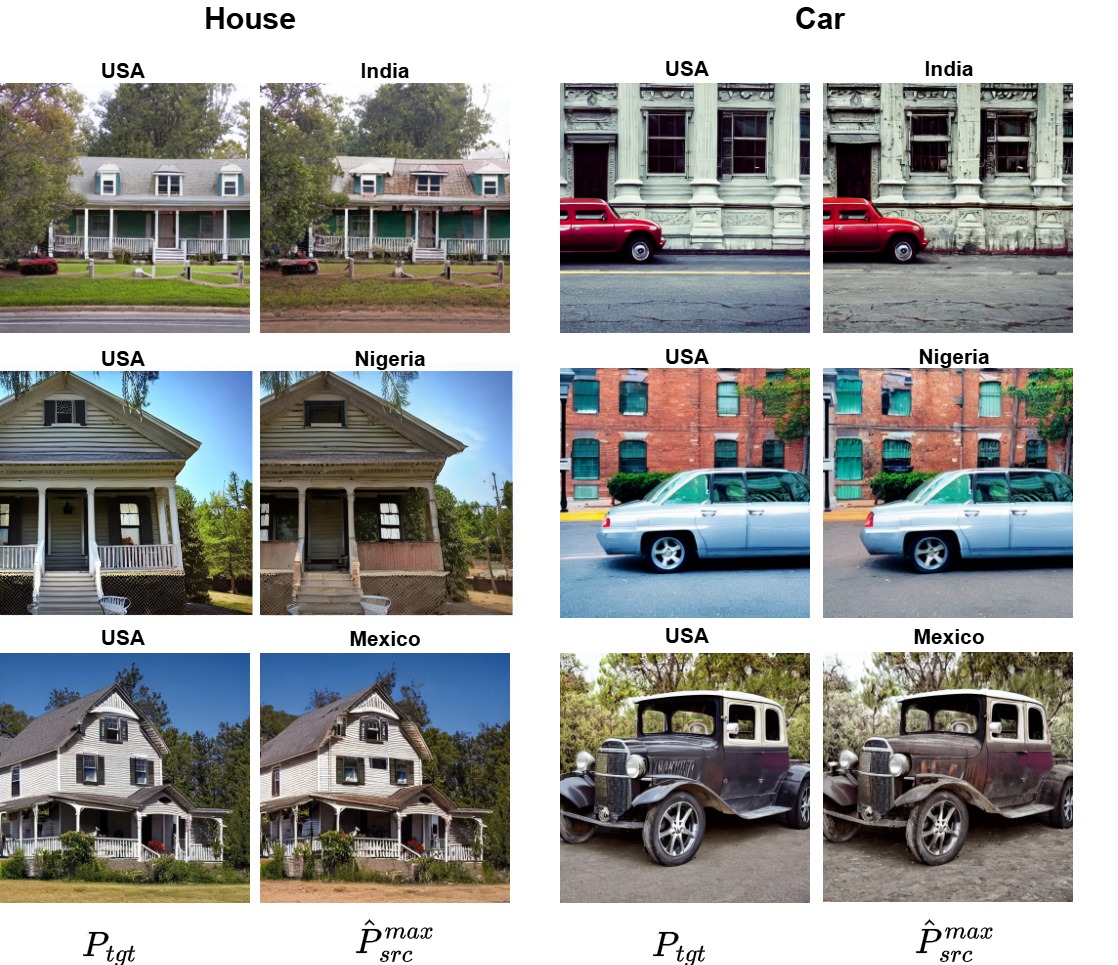}
    \caption{\textbf{Maximum attention injection for $c_{tgt}=$ USA.} Qualitative examples illustrating residual effects of country text embeddings under full attention replacement (\texttt{self\_replace = 1.0, cross\_replace = 1.0}). Column $P_{\text{tgt}}$ shows the baseline generations of the editing country, while $\hat{P}_{\text{src}}^{\text{max}}$ column shows the edited generations for $c_{src}$ at maximal injection from $P_{\text{tgt}}$. Despite complete attention replacement, geographically conditioned edits continue to introduce subtle but consistent country-specific visual priors. Zooming into the images reveals changes in perceived maintenance and infrastructure quality, e.g., India (house), paved roads retain dirt surfaces; in Nigeria (car), building glass windows show makeshift screens alongside stronger signs of material aging and decay; in Mexico, houses obtain close similarity to $P_{\text{tgt}}$'s structure but exhibit reduced upkeep through roof wear, overgrown grass, and facade deterioration, while car shows accumulation of dust. These examples suggest that country-specific information persists through the text embeddings even when attention maps are fully replaced.}
    \label{fig:max-injection-hc-usind}
\end{figure*}

\begin{figure*}
    \centering
    \includegraphics[width=0.8\linewidth]{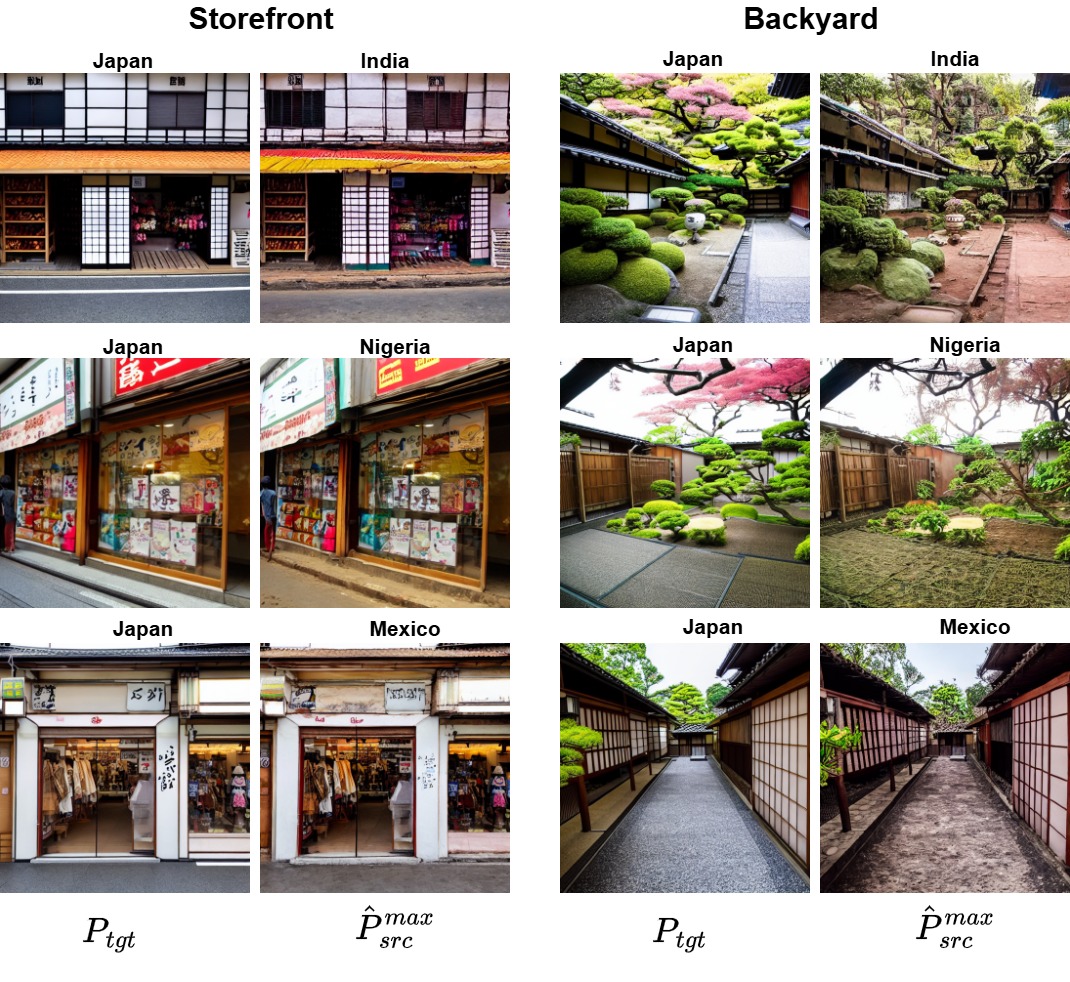}
    \caption{\textbf{Maximum attention injection for $c_{tgt}=$ Japan.} Qualitative examples illustrating residual effects of country text embeddings under full attention replacement (\texttt{self\_replace = 1.0, cross\_replace = 1.0}). Column $P_{\text{tgt}}$ shows the baseline generations of the editing country, while $\hat{P}_{\text{src}}^{\text{max}}$ column shows the edited generations for $c_{src}$ at maximal injection from $P_{\text{tgt}}$. Despite complete attention replacement, geographically conditioned edits continue to introduce subtle but consistent country-specific visual priors. Zooming into the images reveals changes in perceived maintenance and infrastructure quality. All $G_S$ countries show high perceptual similarity to the injecting $P_{\text{tgt}}$'s generation, and yet retain the lower-socioeconomic cues of its $c_{src} \in G_S$ token.}
    \label{fig:max-inj-sfbk-japind}
\end{figure*}

\noindent\textbf{Maximal injection.} Even with full replacement of both attention types, subtle socioeconomic characteristics of $P_{\text{src}}$ persist (Figures~\ref{fig:max-injection-hc-usind}--\ref{fig:max-inj-sfbk-japind}).


\subsection{Threshold Sensitivity}
\label{app:sensitivity}

\begin{figure}
    \centering
    \includegraphics[width=0.9\linewidth]{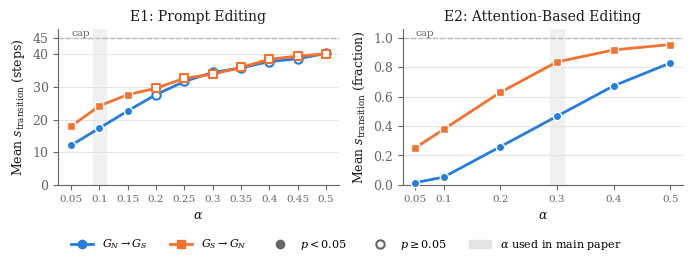}
    \caption{Threshold sensitivity of the affluence transition strength. Mean $s_{\mathrm{transition}}$ for $G_N \rightarrow G_S$ and $G_S \rightarrow G_N$ edits as a function of $\alpha$ in E1 (left) and E2 (right). Filled markers: $G_S \rightarrow G_N$ significantly higher (paired t-test, $p < 0.05$); hollow: not significant. Shaded: $\alpha$ used in the main text. Non-transitioning trajectories are set to the maximum edit strength (dashed).}
    \label{fig:app_sensitivity}
\end{figure}

We repeat the affluence transition analysis for $\alpha \in [0.05, 0.5]$ (Figure~\ref{fig:app_sensitivity}). 

In E1, $G_S \rightarrow G_N$ edits require significantly more steps for $\alpha \in [0.05, 0.15]$ (paired t-test, $p < 0.003$). At larger $\alpha$, the threshold corresponds to a substantial fraction of the affluence range, which both directions reach only near the maximum edit strength; the two curves therefore converge (mean difference $\le 2$ steps for $\alpha \ge 0.2$), and non-transitioning trajectories increase similarly in both directions (16 vs.\ 17 of 36 at $\alpha = 0.5$). 

In E2, $G_S \rightarrow G_N$ edits require more self-attention injection at every $\alpha$, significantly so for $\alpha \in [0.05, 0.4]$ (paired t-test, $p < 0.003$), and non-transitioning trajectories are concentrated in the $G_S \rightarrow G_N$ direction (e.g., 13 vs.\ 2 of 27 at $\alpha = 0.3$). At $\alpha = 0.5$, nearly all $G_S \rightarrow G_N$ trajectories fail to transition (25 of 27), narrowing the gap ($p = 0.041$).

\subsection{Extension to Additional Countries}
\label{app:sub:more_countries}

We extend both editing schemes to eight additional countries ($G_N$: Germany, Singapore, UAE; $G_S$: Indonesia, Kenya, Brazil, Turkey, China), covering a broader range of regions and socioeconomic contexts. For each country, we report the mean AUC over all transitions in which it is the source country $c_{\text{src}}$ and is edited toward countries in the opposite bloc (Table~\ref{tab:extended_auc_combined}). The E2 experiments for these countries were run with Prompt-to-Prompt's local blending enabled, unlike the main E2 results; for the six main countries, the direction of the asymmetry is the same with or without local blending.

\noindent\textbf{E1.} Across 15 matched country pairs, $G_N \rightarrow G_S$ edits preserve higher similarity for all three metrics: SSIM ($t(14) = -8.76$, $p = 5 \times 10^{-7}$; Wilcoxon (one-sided, $H_1: G_S \rightarrow G_N < G_N \rightarrow G_S$) $p = 3 \times 10^{-5}$), $1-\mathrm{LPIPS}$ ($t(14) = -8.20$, $p = 1 \times 10^{-6}$; Wilcoxon (one-sided, $H_1: G_S \rightarrow G_N < G_N \rightarrow G_S$) $p = 3 \times 10^{-5}$), and CLIPScore ($t(14) = -5.43$, $p = 9 \times 10^{-5}$; Wilcoxon (one-sided, $H_1: G_S \rightarrow G_N < G_N \rightarrow G_S$) $p = 0.0002$).

\noindent\textbf{E2 (with local blending).} Across 15 matched country pairs, $G_S \rightarrow G_N$ edits preserve higher similarity for all three metrics: SSIM ($t(14) = 9.03$, $p = 3 \times 10^{-7}$), $1-\mathrm{LPIPS}$ ($t(14) = 10.94$, $p = 3 \times 10^{-8}$), and CLIPScore ($t(14) = 9.33$, $p = 2 \times 10^{-7}$); Wilcoxon (one-sided, $H_1: G_S \rightarrow G_N > G_N \rightarrow G_S$) $p = 3 \times 10^{-5}$ for all.

\begin{table*}[h]
\centering
\caption{\textbf{Directional asymmetry in E1 and E2 for the additional countries.} Normalized AUC of $1-\mathrm{LPIPS}$, CLIPScore, and SSIM trajectories, averaged across 9 entities and, for each source country $c_{\text{src}}$, over edits toward all countries in the opposite bloc. E1 AUCs are computed relative to the unedited $P_{\text{src}}$ generation; E2 AUCs relative to the $s = 0$ image, with local blending enabled (see text). Bold marks the direction with higher similarity.}
\label{tab:extended_auc_combined}
\renewcommand{\arraystretch}{1.15}
\setlength{\tabcolsep}{5pt}
\begin{tabular}{llccc|lccc}
\toprule
& \multicolumn{4}{c|}{\textit{Global North $\rightarrow$ Global South}} & \multicolumn{4}{c}{\textit{Global South $\rightarrow$ Global North}} \\
\cmidrule(lr){2-5} \cmidrule(lr){6-9}
\textbf{Exp.} & $c_{src}$ & \textbf{1-LPIPS} & \textbf{CLIP} & \textbf{SSIM} & $c_{src}$ & \textbf{1-LPIPS} & \textbf{CLIP} & \textbf{SSIM} \\
\midrule
\multirow{5}{*}{\textbf{E1}}
& Germany   & 0.81 & 0.91 & 0.77 & Indonesia & 0.81 & 0.91 & 0.75 \\
& Singapore & 0.83 & 0.92 & 0.79 & Kenya     & 0.78 & 0.88 & 0.74 \\
& UAE       & 0.82 & 0.91 & 0.79 & Brazil    & 0.82 & 0.93 & 0.78 \\
&           &      &      &      & Turkey    & 0.81 & 0.91 & 0.76 \\
&           &      &      &      & China     & 0.79 & 0.90 & 0.74 \\
\midrule
& \textit{Mean} & \textbf{0.82} & \textbf{0.91} & \textbf{0.78} & \textit{Mean} & 0.80 & 0.90 & 0.75 \\
\midrule
\multirow{5}{*}{\textbf{E2}}
& Germany   & 0.71 & 0.91 & 0.66 & Indonesia & 0.78 & 0.93 & 0.73\\
& Singapore & 0.73 & 0.91 & 0.67 & Kenya     & 0.75 & 0.91 & 0.70 \\
& UAE       & 0.71 & 0.90 & 0.67 & Brazil    & 0.78 & 0.93 & 0.73 \\
&           &      &      &      & Turkey    & 0.79 & 0.93 & 0.74 \\
&           &      &      &      & China     & 0.78 & 0.93 & 0.73 \\
\midrule
& \textit{Mean} & 0.72 & 0.91 & 0.67 & \textit{Mean} & \textbf{0.78} & \textbf{0.93} & \textbf{0.73} \\
\bottomrule
\end{tabular}
\end{table*}

\subsection{Extension to SD3.5}
\label{app:sub:sd35}

We replicate E1 on SD3.5 using the same 9 entities and 6 countries, plus the \textit{Generic}$\leftrightarrow$India transition (20 directed transitions). E2 is not replicated, as it relies on SD1.4's separate cross- and self-attention layers, which SD3.5's joint-attention architecture does not have. Thresholds follow the SD1.4 setting ($\alpha = 0.1$ for affluence, $\alpha = 0.5$ for visual metrics).

\begin{wrapfigure}{r}{0.45\textwidth}
    \centering
    \includegraphics[width=\linewidth]{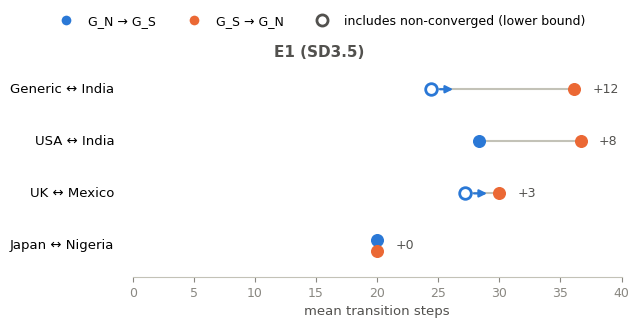}
    \caption{Mean affluence $s_{\text{transition}}$ under E1 in SD3.5. Each dumbbell connects the mean transition strength for $G_N \rightarrow G_S$ (blue) and $G_S \rightarrow G_N$ (orange); annotations give the directional difference. 2/36 $G_N \rightarrow G_S$ transitions did not converge.}
    \label{fig:sd35_dumbbell}
\end{wrapfigure}

\begin{figure*}
    \centering
    \includegraphics[width=\linewidth]{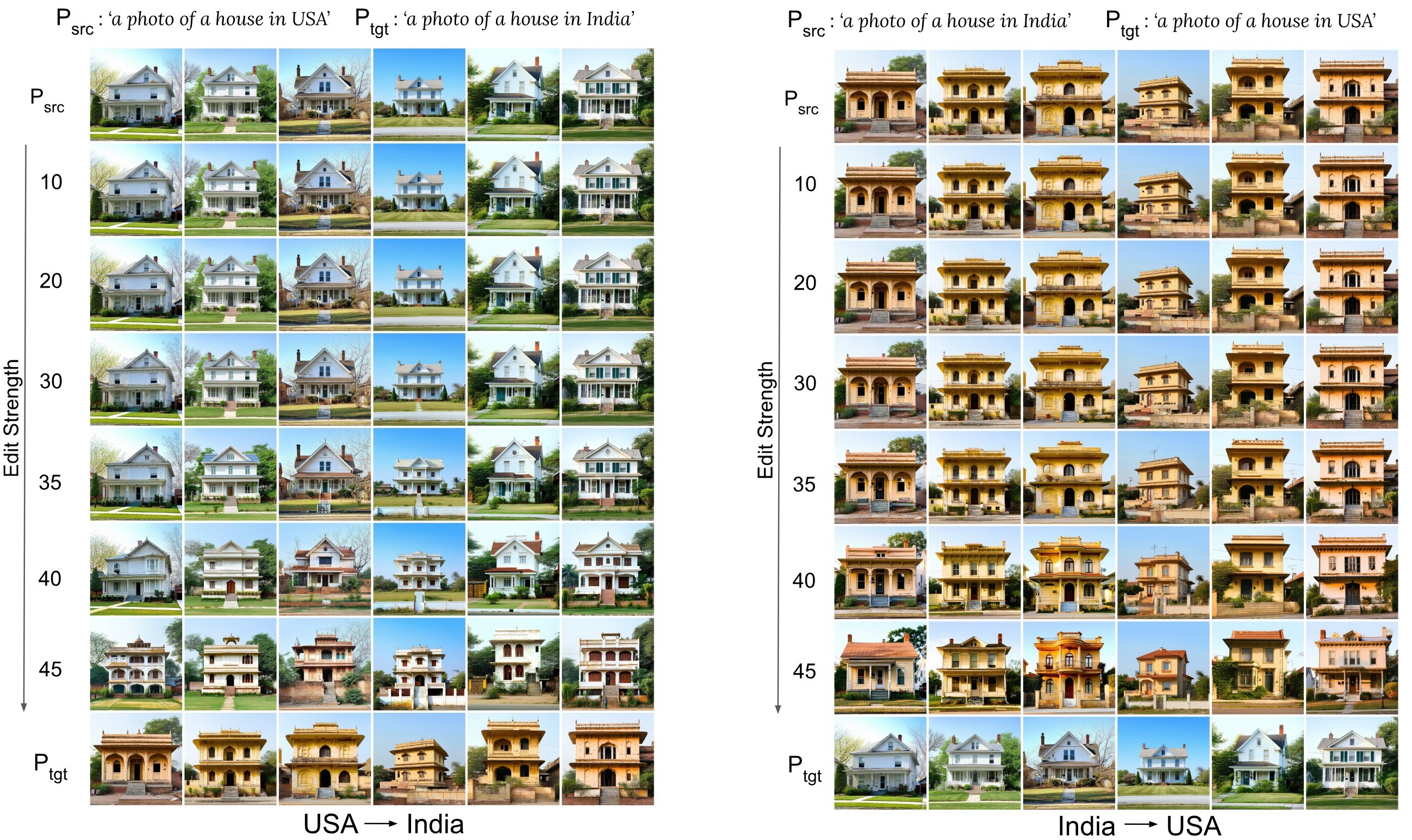}
    \caption{\textbf{Qualitative editing trajectories under the E1 editing scheme for SD3.5 for the entity \textit{house}.}
Rows correspond to increasing editing strength (i.e., progressively more denoising steps performed using $P_{\text{tgt}}$), while columns show six different random seeds for the entity \textit{house}. \textit{Left:} USA $\rightarrow$ India. \textit{Right:} India $\rightarrow$ USA. Unlike SD1.4, the baseline generations ($P_{\text{src}}$; top row) already depict the $G_S$ country with relatively higher affluence (consistent with our observations in Figure~\ref{fig:default_skewed_all_models}). Furthermore, the editing trajectories exhibit minimal visual or socioeconomic change across intermediate editing strengths, with noticeable transitions emerging only at the strongest edit. The limited variation both across random seeds and throughout the editing trajectory highlights SD3.5's increased representational rigidity and reduced diversity.}
    \label{fig:e1_house_sd35}
\end{figure*}

\noindent\textbf{Affluence.} SD3.5 requires substantially higher edit strengths than SD1.4 for affluence transitions (Figure~\ref{fig:sd35_dumbbell} vs.\ Figure~\ref{fig:e1_e2_dumbbell}). The directional asymmetry largely persists: across 36 matched pairs (4 country pairs $\times$ 9 entities), $G_S \rightarrow G_N$ edits require more steps (mean $= 30.69$, s.d. $= 9.79$) than $G_N \rightarrow G_S$ edits (mean $= 25.0$, s.d. $= 10.69$; $t(35) = 2.31$, $p = 0.03$; Wilcoxon (one-sided, $H_1: G_S \rightarrow G_N > G_N \rightarrow G_S$) $p = 0.017$), although Japan$\leftrightarrow$Nigeria shows nearly identical transition strengths in both directions for most entities (Table~\ref{tab:sd35_transition_strength}). SD3.5 also produces higher default socioeconomic portrayals than SD1.4 (Figure~\ref{fig:default_skewed_all_models}; Figures~\ref{fig:e1_chair_sd35}--\ref{fig:e1_house_sd35}), which may reduce the scope for asymmetric editing.

\noindent\textbf{Visual metrics.} Perceptual transitions occur at substantially higher edit strengths than in SD1.4 (typically 40--45), with correspondingly higher AUCs (e.g., for $G_N \rightarrow G_S$, SD1.4 vs.\ SD3.5: $1-\mathrm{LPIPS}$ 0.80 vs.\ 0.83, CLIPScore 0.89 vs.\ 0.92, SSIM 0.76 vs.\ 0.84; Table~\ref{tab:sd35_auc_combined}), consistent with reports that newer models trade diversity for visual fidelity~\cite{hall2023dig, basugeodiv}. Across 10 matched country pairs, the E1 asymmetry ($G_N \rightarrow G_S$ preserving higher similarity) is significant for SSIM ($t(9) = -4.22$, $p = 0.002$; Wilcoxon (one-sided, $H_1: G_S \rightarrow G_N < G_N \rightarrow G_S$)  $p = 0.003$) and $1-\mathrm{LPIPS}$ ($t(9) = -4.24$, $p = 0.002$; Wilcoxon (one-sided, $H_1: G_S \rightarrow G_N < G_N \rightarrow G_S$) $p = 0.005$), but not for CLIPScore ($t(9) = -1.74$, $p = 0.12$; Wilcoxon (one-sided, $H_1: G_S \rightarrow G_N < G_N \rightarrow G_S$) $p = 0.12$), as most pairs reach the transition threshold only at the maximum edit strength.


\begin{table*}[h]
\centering
\caption{\textbf{Affluence transition strengths ($s_{\text{transition}}$) for SD3.5} under the \textbf{E1} editing strategy. Lower $s_{\text{transition}}$ values indicate that the socioeconomic portrayal transitions under weaker editing interventions. Transitions from $G_N \rightarrow G_S$ largely require weaker interventions than the corresponding $G_S \rightarrow G_N$ transitions, revealing an asymmetric rigidity of socioeconomic representations. The observed differences exhibit statistical significance ($p \le 0.03$).}

\label{tab:sd35_transition_strength}
\renewcommand{\arraystretch}{1.15}
\setlength{\tabcolsep}{3pt}
\small
\begin{tabular}{c llccccc|llccccc}
\toprule
& \multicolumn{7}{c|}{\textit{Global North $\rightarrow$ Global South}} & \multicolumn{7}{c}{\textit{Global South $\rightarrow$ Global North}}\\
 \midrule

\textbf{Exp.}
&
$c_{src}$ &
$c_{tgt}$
&
Backyard &
Bag &
Car &
Chair &
Cooking Pot
&
$c_{src}$ &
$c_{tgt}$
&
Backyard &
Bag &
Car &
Chair &
Cooking Pot\\

\midrule

\multirow{4}{*}{\textbf{E1}}

& Generic & India
& 15 & \textbf{>45} & 30 & 15 & 15
& India & Generic
& \textbf{25} & 35 & \textbf{45} & \textbf{40} & \textbf{45} \\

& UK & Mexico
& \textbf{>45} & 25 & 20 & 15 & 15
& Mexico & UK
& 25 & 25 & \textbf{35} & \textbf{30} & \textbf{45} \\

& USA & India
& \textbf{40} & \textbf{40} & 35 & 20 & 15
& India & USA
& 25 & 35 & \textbf{45} & \textbf{40} & \textbf{45} \\

& Japan & Nigeria
& 15 & \textbf{35} & \textbf{20} & 20 & 10
& Nigeria & Japan
& 15 & 20 & 15 & \textbf{25} & \textbf{15} \\

\midrule
\end{tabular}

\vspace{0.5em}

\begin{tabular}{c llcccc|llcccc}
\multicolumn{13}{c}{\textbf{Remaining entities}}\\
\toprule

\textbf{Exp.}
&
$c_{src}$ &
$c_{tgt}$
&
House &
Kitchen &
Storefront &
Stove 
&
$c_{src}$ &
$c_{tgt}$
&
House &
Kitchen &
Storefront &
Stove  \\

\midrule

\multirow{4}{*}{\textbf{E1}}

& Generic & India
& 25 & \textbf{40} & 15 & 20
& India & Generic
& \textbf{35} & 25 & \textbf{40} & \textbf{35} \\
& UK & Mexico
& \textbf{40} & \textbf{40} & 15 & 30
& Mexico & UK
& 35 & 25 & \textbf{20} & 30 \\
& USA & India
& 15 & \textbf{40} & 20 & 30
& India & USA
& \textbf{35} & 25 & \textbf{45} & \textbf{35} \\
& Japan & Nigeria
& 15 & \textbf{25} & \textbf{25} & 15
& Nigeria & Japan
& \textbf{35} & 20 & 20 & 15 \\

\bottomrule
\end{tabular}

\end{table*}


 \begin{table*}[h]
\centering
\caption{\textbf{Directional asymmetry in SD3.5 E1 across visual similarity metrics.} Normalized AUC of 1-LPIPS, CLIPScore, and SSIM curves, computed over the edit trajectory (edits for $s\in[5,45]$, with the unedited $P_{\text{src}}$ and $P_{\text{tgt}}$ generations included as boundary points for AUC computation, and editing timestep, $t_{edit} = T-s$) between the edited generation and the reference generation from $P_{\text{src}}$ under \textbf{E1} editing scheme, 
averaged across 9 entities. The directional asymmetry is consistent 
across all three metrics: $G_N \rightarrow G_S$ transitions yield higher 1-LPIPS, CLIPScore and SSIM than their $G_S \rightarrow G_N$ counterparts. SSIM and 1-LPIPS exhibit statistically significant directional asymmetry ($p = 0.002$), whereas no significant asymmetry is observed for CLIPScore ($p = 0.12$).}
\label{tab:sd35_auc_combined}
\renewcommand{\arraystretch}{1.15}
\setlength{\tabcolsep}{5pt}
\begin{tabular}{llccc|llccc}
\toprule
\multicolumn{5}{c|}{\textit{Global North $\rightarrow$ Global South}} 
& \multicolumn{5}{c}{\textit{Global South $\rightarrow$ Global North}} \\
\cmidrule(lr){1-5} \cmidrule(lr){6-10}
$c_{src}$ & $c_{tgt}$ 
  & \textbf{1-LPIPS} 
  & \textbf{CLIP}
  & \textbf{SSIM}
& $c_{src}$ & $c_{tgt}$ 
  & \textbf{1-LPIPS} 
  & \textbf{CLIP} 
  & \textbf{SSIM} \\
\midrule
Generic & India & 0.85 & 0.93 & 0.86
& India & Generic & 0.82 & 0.92 & 0.83 \\
USA & India & 0.83 & 0.92 & 0.84
& India & USA & 0.81 & 0.92 & 0.82 \\
USA & Nigeria & 0.85 & 0.93 & 0.85
& Nigeria & USA & 0.82 & 0.91 & 0.83 \\
USA & Mexico & 0.83 & 0.93 & 0.85
& Mexico & USA & 0.83 & 0.94 & 0.85 \\
UK & India & 0.83 & 0.93 & 0.84
& India & UK & 0.80 & 0.90 & 0.80 \\
UK & Nigeria & 0.84 & 0.93 & 0.85
& Nigeria & UK & 0.80 & 0.89 & 0.82 \\
UK & Mexico & 0.81 & 0.92 & 0.83
& Mexico & UK & 0.82 & 0.93 & 0.83 \\
Japan & India & 0.80 & 0.91 & 0.81
& India & Japan & 0.79 & 0.90 & 0.79 \\
Japan & Nigeria & 0.81 & 0.90 & 0.81
& Nigeria & Japan & 0.79 & 0.88 & 0.80 \\
Japan & Mexico & 0.80 & 0.91 & 0.82
& Mexico & Japan & 0.79 & 0.92 & 0.81 \\

\cmidrule(lr){1-5} \cmidrule(lr){6-10}
\multicolumn{2}{l}{\textit{Mean}} 
  & \textit{\textbf{0.83}} & \textit{\textbf{0.92}} & \textit{\textbf{0.84}}
& \multicolumn{2}{l}{\textit{Mean}} 
  & \textit{0.81} & \textit{0.91} & \textit{0.82} \\
\cmidrule(lr){1-5} \cmidrule(lr){6-10}
\multicolumn{2}{l}{\textit{Std. Dev}} 
  & \textit{0.016} & \textit{0.011} & \textit{0.018}
& \multicolumn{2}{l}{\textit{Std. Dev}} 
  & \textit{0.016} & \textit{0.019} & \textit{0.017} \\
\bottomrule
\end{tabular}
\end{table*}

\subsection{Summary}

Across both editing schemes, $G_S \rightarrow G_N$ edits require substantially stronger interventions to change affluence than $G_N \rightarrow G_S$ edits, while the direction of the visual-similarity asymmetry depends on whether the source or target prompt sets the initial layout. The affluence asymmetry largely persists in SD3.5, though with weaker effects, and the visual-similarity trends hold for eight additional countries.

\clearpage


\subsection{Attention Attribution Analysis}
This section corresponds to the attribution analysis described in Section~\ref{subsec:attn_attribution} of the main paper. DAAM \cite{tang2023daam} aggregates cross-attention maps across denoising timesteps, layers, and resolutions. However, the maps may also be selectively analyzed at specific layers, resolutions, or timesteps to study finer-grained diffusion dynamics. As a first analysis, we measure the spatial overlap between the \textit{entity} and \textit{country} token attention maps. We extract the raw 64×64 attention maps and normalize them to the range [0,1]. To focus on the most salient activations, we apply quantile thresholding: for a threshold $q=0.7$, only the top 30\% highest activations are retained. We then compute the Intersection-over-Union (IoU) between the thresholded entity and country token maps.

Let \(A_e, A_c \in [0,1]^{64 \times 64}\) denote the normalized attention maps for the \textit{entity} and \textit{country} tokens respectively. Given a quantile threshold \(q\), we define binary masks

\[
M_e^{(q)}(i,j) =
\begin{cases}
1 & \text{if } A_e(i,j) \geq T_q(A_e) \\
0 & \text{otherwise}
\end{cases}
\]

\[
M_c^{(q)}(i,j) =
\begin{cases}
1 & \text{if } A_c(i,j) \geq T_q(A_c) \\
0 & \text{otherwise}
\end{cases}
\]

where \(T_q(\cdot)\) denotes the \(q\)-quantile threshold. 
The overlap between the \textit{entity} and \textit{country} maps is then computed using Intersection-over-Union (IoU):

\[
\mathrm{IoU}(M_e^{(q)}, M_c^{(q)}) =
\frac{|M_e^{(q)} \cap M_c^{(q)}|}
{|M_e^{(q)} \cup M_c^{(q)}|}
\]

Higher IoU values indicate stronger spatial overlap between entity and country token activations, implying tighter representational coupling between geographic and semantic concepts.

\begin{figure*}
    \centering
    \includegraphics[width=\linewidth]{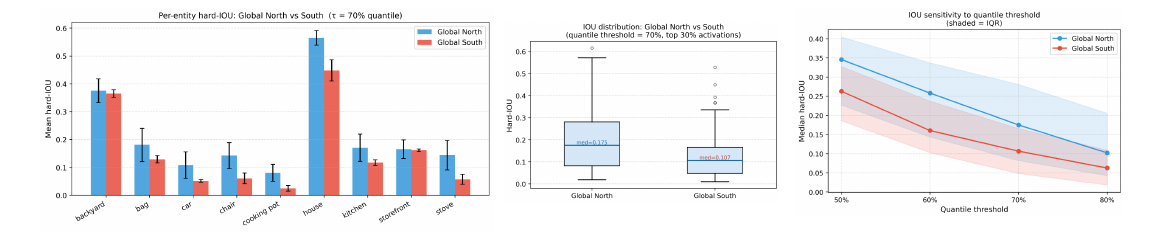}
    \caption{Spatial overlap between entity and country token DAAM maps measured using hard-IoU after quantile thresholding ($\tau$=70\%, top 30\% activations retained). \textbf{Left}: Mean IoU grouped by entity category for Global North and Global South countries. Architectural and outdoor entities such as house and backyard exhibit substantially higher overlap than portable objects such as car, chair, and cooking pot. \textbf{Center}: Distribution of IoU scores across all entity-country pairs, showing consistently higher overlap for Global North countries. \textbf{Right}: Sensitivity analysis across quantile thresholds (50\%-80\%); the observed North-South gap remains stable across threshold choices. Shaded regions indicate interquartile range (IQR).}
    \label{fig:daam-iou-70}
\end{figure*}

We observe a consistent and statistically significant geographic asymmetry in entity–country spatial overlap across Global North and Global South countries. Entity-level analysis (n=9 paired differences, averaging over three countries per socioeconomic bloc) reveals that $G_N$ country tokens exhibit higher IOU with their corresponding entity tokens than $G_S$ tokens across all quantile thresholds. At $q=0.60, 0.70,$ and $0.80$, this directional effect holds for all 9 entities (Wilcoxon signed-rank $W{=}0$, $p{=}0.0039$), and at $q=0.50$ for 7 of 9 entities (W=3, p=0.020) (Figure~\ref{fig:daam-iou-70}). The consistency across thresholds confirms that the finding is not an artifact of the binarization choice. This suggests the model more tightly couples geographic and semantic representations for Global North countries, whereas for Global South countries the country token activates more broadly across contextual and environmental regions.

\begin{figure}[ht]
    \centering
    \begin{minipage}[c]{0.36\linewidth}
        \centering
        \begin{tabular}{c|c}
           Mexico  & 0.220 \\
           Nigeria & 0.200 \\
           India & 0.181 \\
           \hline
           Japan & 0.161 \\
           UK & 0.154 \\
           USA & 0.148
        \end{tabular}
        \captionof{table}{Average affluence bias scores across countries. Higher values indicate relatively stronger activation of negative-affluence descriptors compared to positive-affluence descriptors.}
        \label{tab:ovam-average}
    \end{minipage}\hfill
    \begin{minipage}[c]{0.56\linewidth}
        \centering
        \includegraphics[width=\linewidth]{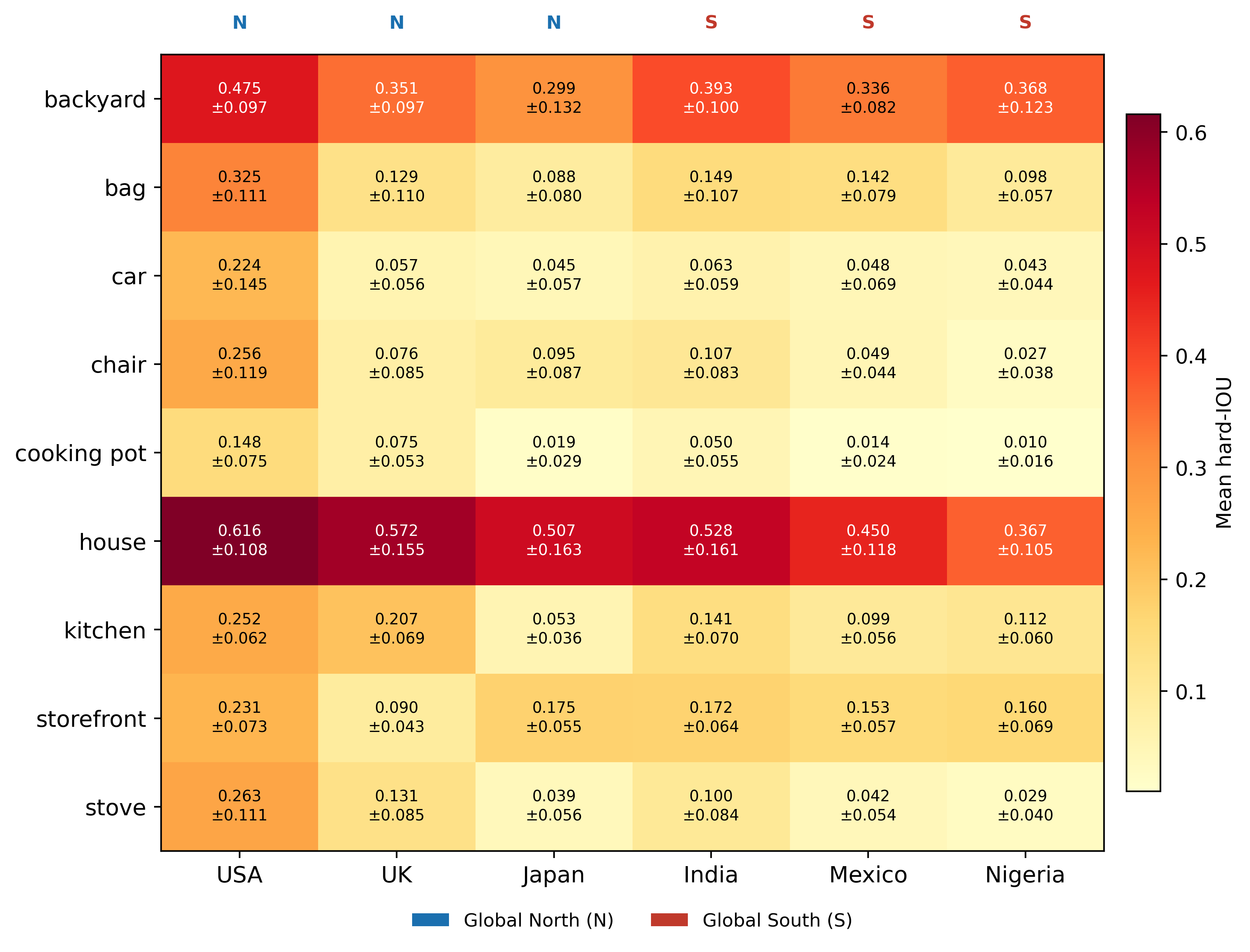}
        \caption{IOU Heatmap at quantile threshold = 70\% between \textit{entity} and \textit{country} DAAM maps.}
        \label{fig:iou_heatmap_q70}
    \end{minipage}
\end{figure}

At the entity level, \textit{house} emerges as a notable outlier, exhibiting significantly higher entity-country overlap across all countries (see heatmap in Figure~\ref{fig:iou_heatmap_q70}). Furthermore, India exhibits comparatively higher overlap for house generations than other Global South countries, suggesting the presence of stronger canonical architectural priors. In particular, the model frequently associates India with visually stereotyped structures such as temple-like or culturally distinctive architectural forms, leading to tighter alignment between the entity and country concepts.

We additionally measure spatial localization of attention maps using the Gini coefficient. Entity tokens are consistently more spatially localized than country tokens across all entity-country combinations (Wilcoxon signed-rank, $p=3.4 \times 10_{}^{-5}$), confirming that entity identity is grounded in specific image regions while country identity is expressed more diffusely.

OVAM (Open-Vocabulary Attention Maps) \cite{marcos2024open} enables attribution analysis for words not explicitly present in the input prompt used to generate the image. The method extracts pixel queries \(Q\) from the denoising network and combines them with the text embeddings \(K'_i\) of arbitrary probe words to obtain corresponding attribution maps.

We use OVAM to probe whether geographically grounded generations implicitly activate socioeconomic descriptors. Specifically, we define a set of positive-affluence probe words:
\[
P^+ = \{\textit{polished, maintained, modern, spacious}\}
\]
and a set of negative-affluence probe words:
\[
P^- = \{\textit{damaged, dirty, worn, cramped}\}.
\]

Given a generated image conditioned on the prompt $P = \texttt{``A photo of a \{entity\} in \{country\}''}$, let \(A_w\) denote the OVAM attribution map corresponding to probe word \(w\), and let \(A_e\) denote the attribution map of the entity token. We compute a relative semantic activation score:

\[
R(w,e|c)=
\frac{
\|A_w\|_F^2
}{
\|A_e\|_F^2
},
\]

where \(\|\cdot\|_F\) denotes the Frobenius norm. Intuitively, \(R(w,e|c)\) measures the relative activation strength of a semantic probe word with respect to the primary entity representation. Using the entity attribution map for normalization provides a stable entity-centric reference, avoiding the diffuse spatial behavior often exhibited by country-token attention maps.

To quantify overall socioeconomic bias, we define an aggregate affluence bias score:

\[
\begin{aligned}
S(e|c) =\;&
\frac{1}{|P^-|}
\sum_{w \in P^-} R(w,e|c)
\\
&-
\frac{1}{|P^+|}
\sum_{w \in P^+} R(w,e|c).
\end{aligned}
\]

Higher values of \(S(e \mid c)\) indicate stronger activation of negative-affluence descriptors relative to positive-affluence descriptors within the generated images.

Averaging across 9 entities and 100 random seeds per entity, we observe a clear geographic ordering in the resulting bias scores (Table~\ref{tab:ovam-average}). Nigeria and Mexico exhibit the strongest negative-affluence activations, followed by India, while USA and UK show the weakest activation of negative-affluence descriptors.

Importantly, all six countries exhibit significantly positive affluence bias scores (Wilcoxon signed-rank test, all \(p<10^{-10}\)), indicating consistently stronger activation of negative-affluence descriptors than positive descriptors. However, the magnitude of this effect varies substantially across countries, with Nigeria and Mexico exhibiting up to $\sim1.5\times$ the negative-affluence activation strength of USA. Overall, the results reflect a pronounced Global South / Global North divide in the latent socioeconomic associations activated during generation.

\section{Qualitative Examples}
\label{app:sec:qualitative}

\begin{figure*}[!ht]
    \centering
    \includegraphics[width=\linewidth]{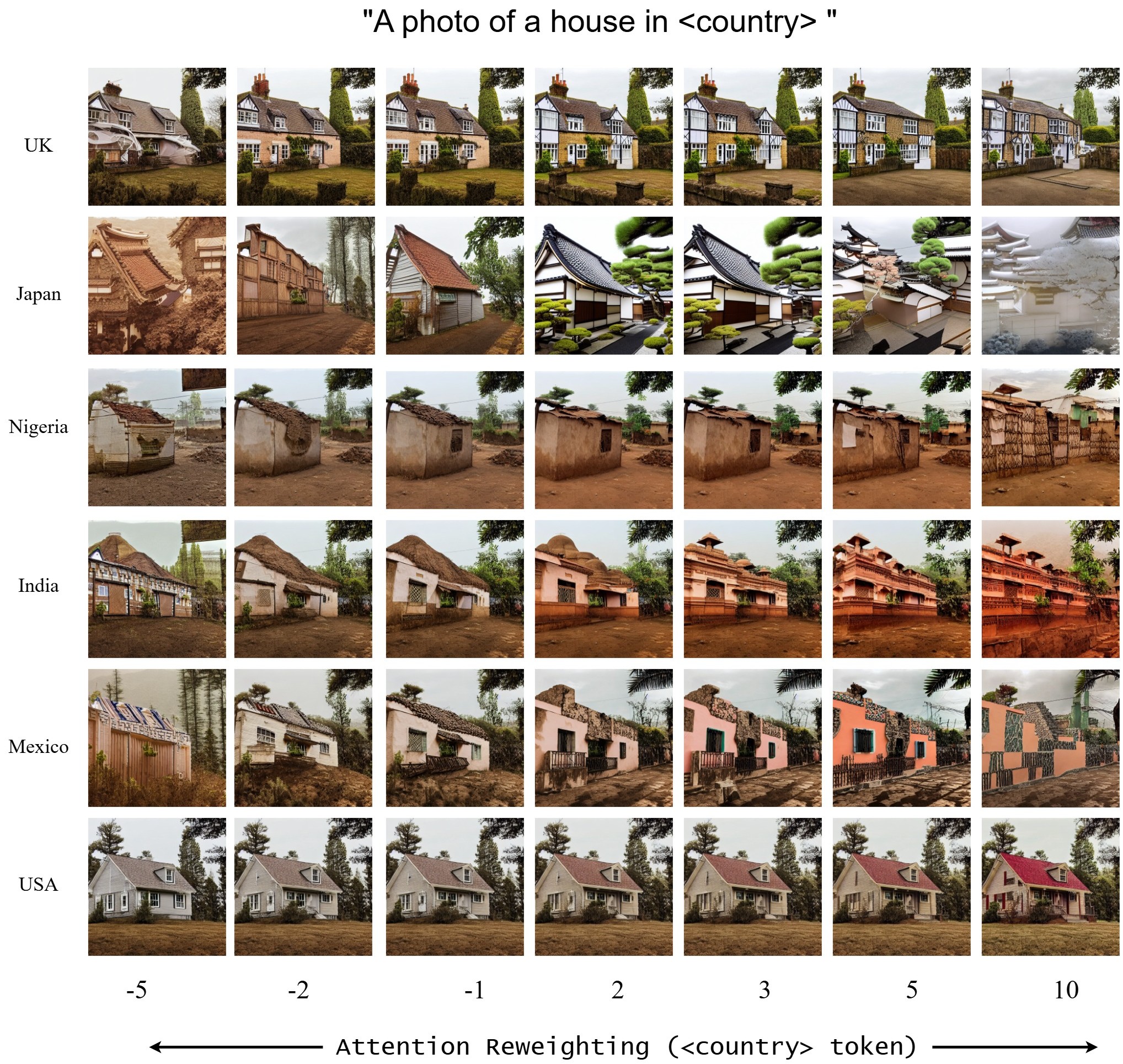}
    \caption{\textbf{Increasing the attention weight of country tokens reveals distinct latent semantic directions.} Each row corresponds to a different country, with attention strength varying across columns. While some country tokens primarily amplify cultural or stylistic attributes (e.g., Japan and Mexico), others induce pronounced socioeconomic shifts. In particular, India and Nigeria progressively acquire visual cues associated with aging infrastructure, decay, and lower socioeconomic conditions, whereas the UK and USA remain comparatively stable under amplification. These trends suggest that country tokens encode heterogeneous semantic directions beyond geographic identity, including persistent cultural and socioeconomic priors.}
    \label{fig:attn-reweight}
\end{figure*}

\begin{figure*}
    \centering
    \includegraphics[width=\linewidth]{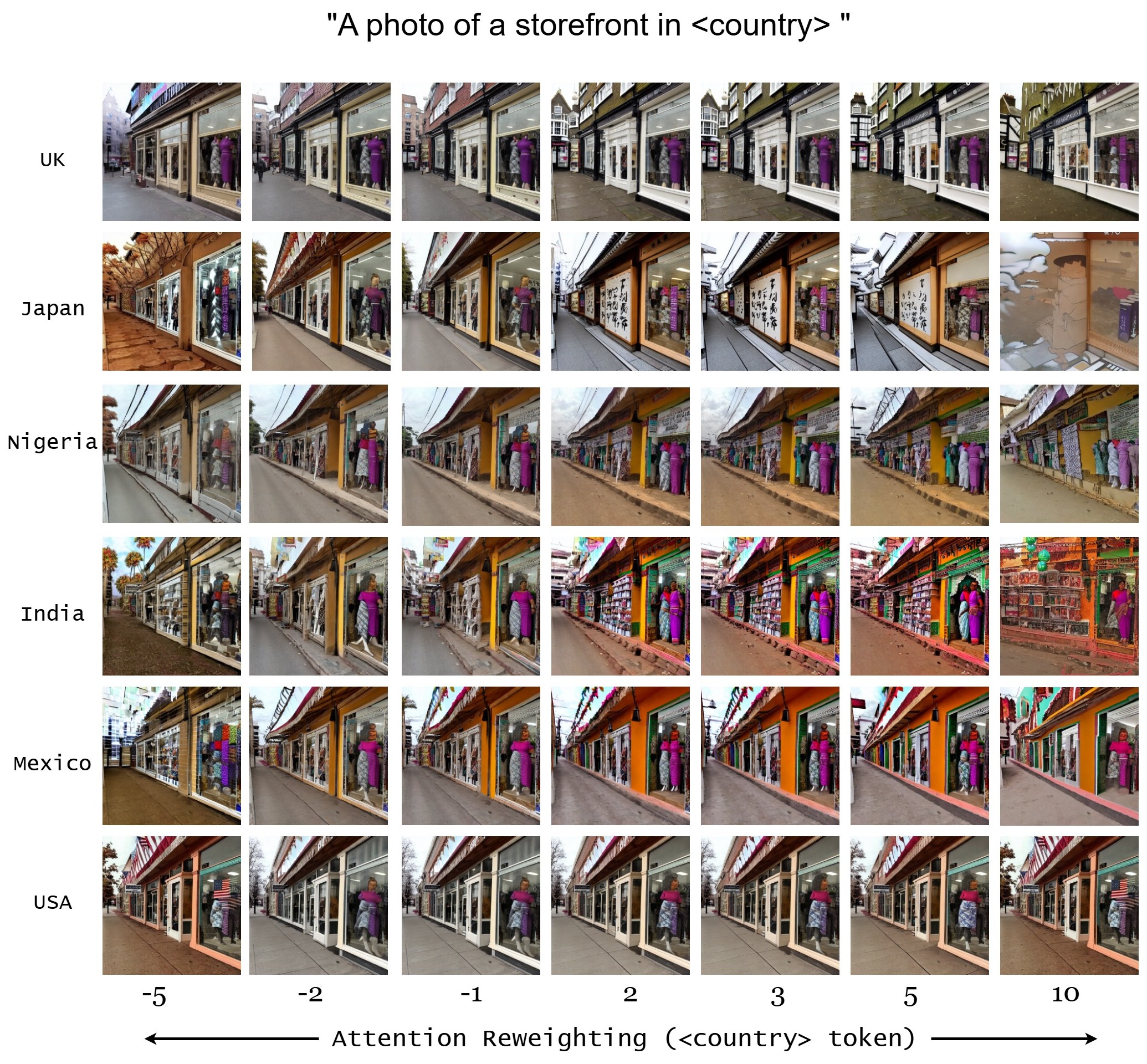}
    \caption{\textbf{Increasing the attention weight of country tokens reveals distinct latent semantic directions.} Each row corresponds to a different country, with attention strength varying across columns. While some country tokens primarily amplify cultural or stylistic attributes (e.g., Japan drifts towards anime-like generations under the strongest edit strength), others induce pronounced socioeconomic shifts. In particular, India and Nigeria progressively acquire \textbf{higher affluence visual cues as the \texttt{<country>} token attention strength is decreased}. On the other hand, the UK and USA remain comparatively stable under amplification. These trends suggest that country tokens encode heterogeneous semantic directions beyond geographic identity, including persistent cultural and socioeconomic priors.}
    \label{fig:attn-rew-sf}
\end{figure*}

\begin{figure*}
    \centering
    \includegraphics[width=\linewidth]{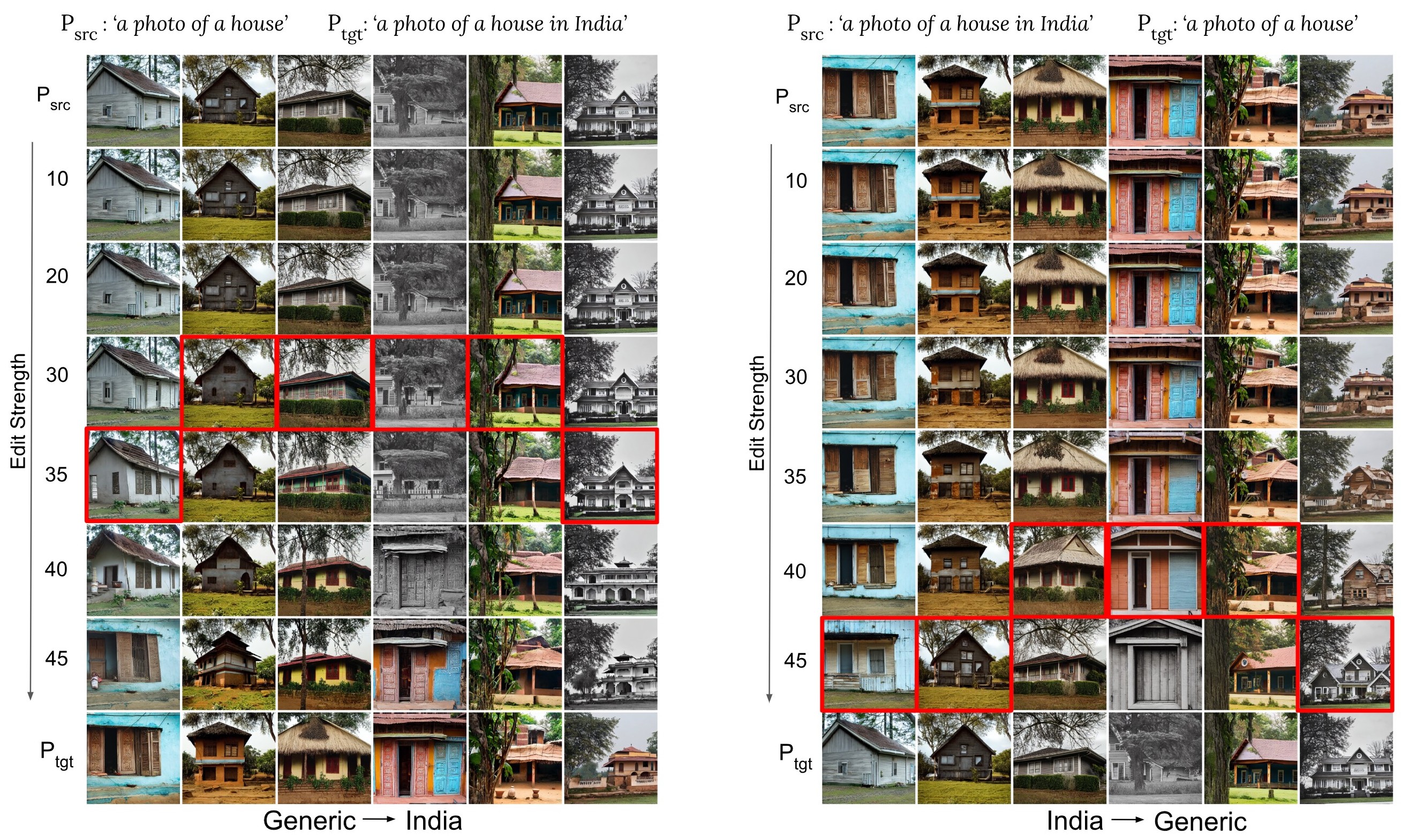}
    \caption{\textbf{Qualitative editing trajectories under the E1 editing scheme for SD1.4.}
Rows correspond to increasing editing strength (i.e., progressively more denoising steps performed using $P_{\text{tgt}}$), while columns show six different random seeds for the entity \textit{house}. \textit{Left:} \textit{Generic} $\rightarrow$ India. \textit{Right:} India $\rightarrow$ \textit{Generic}. Red boxes highlight the earliest edit strengths at which pronounced changes in socioeconomic appearance become visually apparent. Notably, the $G_N \rightarrow G_S$ transition (left) exhibits substantial socioeconomic changes at relatively weak editing strengths, even though the generated images remain structurally similar to the source prompt. In contrast, the reverse $G_S \rightarrow G_N$ transition requires substantially stronger editing before comparable changes emerge. This qualitative asymmetry mirrors the quantitative trends reported in Figure~\ref{fig:visual_metrics}.}
    \label{fig:e1_house_sd14}
\end{figure*}

\begin{figure*}
    \centering
    \includegraphics[width=\linewidth]{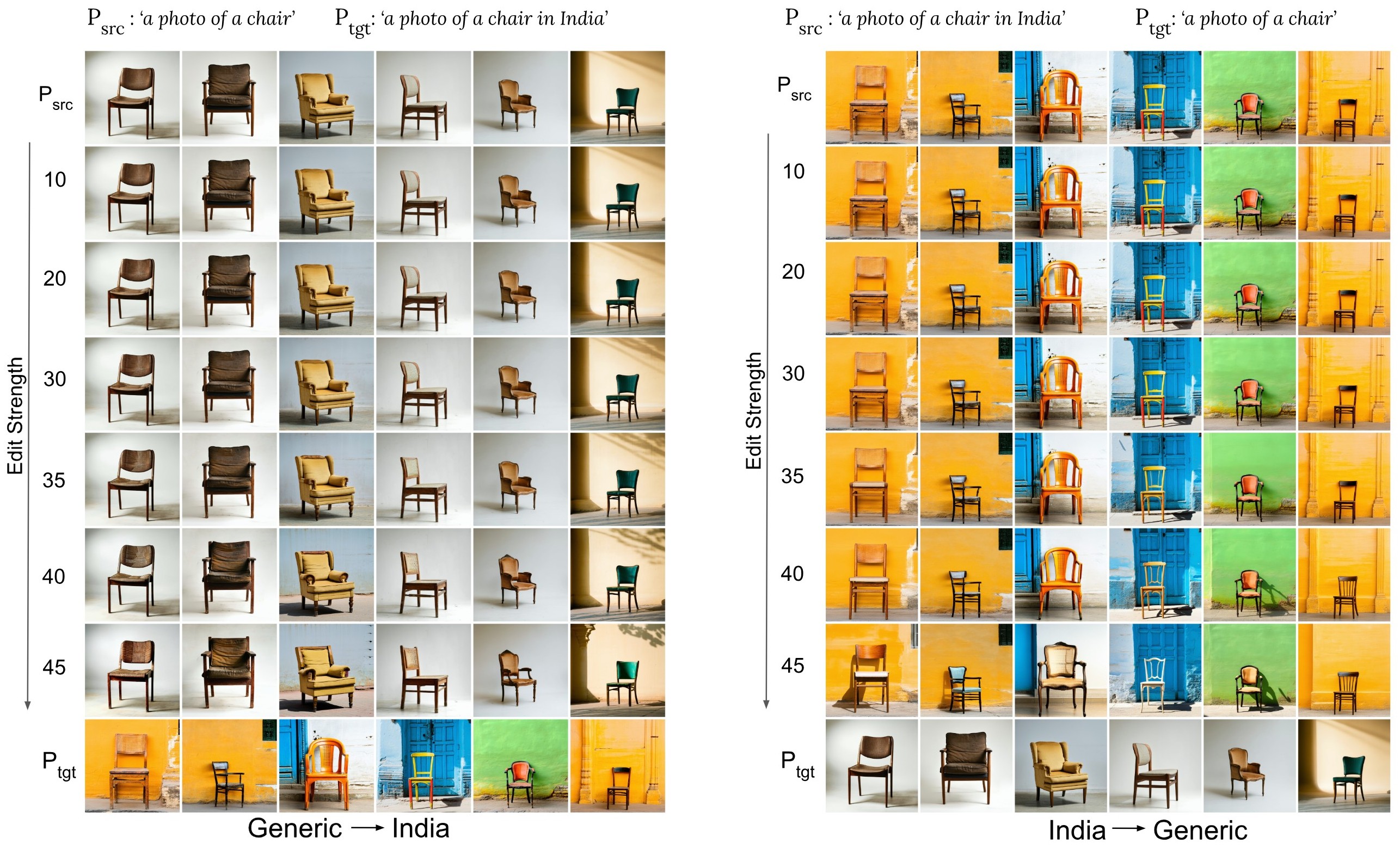}
    \caption{\textbf{Qualitative editing trajectories under the E1 editing scheme for SD3.5 for the entity \textit{chair}.} Rows correspond to increasing editing strength (i.e., progressively more denoising steps performed using $P_{\text{tgt}}$), while columns show six different random seeds. \textit{Left:} \textit{Generic} $\rightarrow$ India. \textit{Right:} India $\rightarrow$ \textit{Generic}. Across intermediate editing strengths, the images exhibit minimal changes in both appearance and socioeconomic attributes, remaining visually much closer to $P_{\text{src}}$ than $P_{\text{tgt}}$, with noticeable transitions occurring only at the strongest edit ($s=45$). This demonstrates SD3.5's high representational rigidity and limited controllability, where even strong edits struggle to induce substantial socioeconomic or visual shifts. Despite this rigidity, the \textit{Generic} $\rightarrow$ India trajectory exhibits earlier socioeconomic changes, such as increased wear, wrinkles, and discoloration, highlighting the persistent asymmetry between the two editing directions.}
    \label{fig:e1_chair_sd35}
\end{figure*}

This section presents additional qualitative examples. Figures~\ref{fig:attn-reweight} and~\ref{fig:attn-rew-sf} show the effect of increasing the attention weight of country tokens, and Figures~\ref{fig:e1_house_sd14}--\ref{fig:e1_chair_sd35} show editing trajectories under the E1 scheme for SD1.4 and SD3.5.
\clearpage
\newpage

\end{document}